\documentclass{article}

\usepackage{iclr2027_conference, times}

\usepackage[utf8]{inputenc}
\usepackage[T1]{fontenc}
\usepackage{aas_macros}
\usepackage{wrapfig}

\usepackage{notations}
\usepackage{subcaption}  % in the preamble
\usepackage{stmaryrd}
\usepackage{amsmath}
\usepackage{xcolor}
\usepackage{tikz}
\usepackage{standalone}
\usepackage{graphicx}
\usepackage{todonotes}
\usepackage{placeins}
\usetikzlibrary{positioning,arrows.meta,fit,backgrounds,calc}
\usepackage{amssymb}
\definecolor{shared}{RGB}{33,102,172}
\definecolor{resid} {RGB}{27,150,118}
\definecolor{aux}   {RGB}{136,65,157}
\definecolor{frozen}{RGB}{90,90,100}
\definecolor{latent}{RGB}{214,158,30}
\definecolor{lossc} {RGB}{200,40,55}

\usepackage[colorlinks=false]{hyperref}
\usepackage[capitalize,noabbrev]{cleveref}

\usepackage{tikz}
\usetikzlibrary{
    decorations.pathmorphing,
    positioning,
    decorations.shapes,
    shapes.geometric,  
    arrows.meta,      
    fit,             
}
\usepackage{placeins}
\usepackage{xcolor}

\newcommand{\rev}[1]{{#1}}  % colour off for camera-ready (was blue)
\newcommand{\lf}[1]{{#1}}  % colour off for camera-ready (was orange)
\usepackage[most]{tcolorbox}
\newtcolorbox{conclusionbox}{
  colback=blue!5,        % Background color
  colframe=blue!75!black, % Border color
  coltitle=black,        % Title text color
  fonttitle=\bfseries,   % Title font style
  boxrule=1pt,           % Border thickness
  arc=1mm,               % Rounded corners
  left=2mm,              % Left padding
  right=2mm,             % Right padding
  top=1mm,               % Top padding
  bottom=1mm,            % Bottom padding
}

\title{FAME: Factorized Astronomical Multimodal Embeddings}
\author{
  Ilay Kamai$^{1}$\thanks{Corresponding author.},
  Hagai B.\ Perets$^{1}$,
  Alex M.\ Bronstein$^{1,2}$ \\[3pt]
  $^{1}$ Technion,
  $^{2}$ Institute of Science and Technology Austria (ISTA) \\
  \texttt{ilay.kamai@campus.technion.ac.il}
}
\date{}

\iclrfinalcopy

\begin{document}

\maketitle
\begin{abstract}
Stellar astrophysics observes the same stars through different instruments, across surveys with vastly different noise, resolution, and coverage, and some key properties, like stellar age, are not measured by any single one of them. Building a foundation model that combines these modalities therefore remains an open challenge.
We present FAME, a foundation model for stellar astrophysics that combines seven modalities from six large-scale surveys via pretrained modality-specific encoders and a small alignment module. FAME departs from classical multimodal alignment in two ways. Its latent space is factorized into a shared and a residual subspace, so that aligning the modalities preserves what each one holds alone. The shared subspace is trained with a joint-embedding objective extended by a graph-Laplacian penalty over catalogued physical coordinates.
Under frozen linear probing, FAME outperforms unaligned features, \lf{is more label-efficient than a single-latent alignment baseline,} \rev{and leads each of four existing astrophysics
foundation models on \lf{at least five of seven targets}}. \lf{Against a fully supervised model it is more label-efficient on every label at small budgets, and on [Fe/H], age and activity at every budget;} \lf{when the surveys that measure activity or $v\sin i$ are withheld, FAME still recovers them} (\lf{$R^2=0.53$ and $0.62$}), where a supervised model trained under the same schedule retains little (\lf{$0.08$ and $0.16$}). \lf{Rare stellar populations are better decoded from the residual than from the shared subspace,} and the representation supports cross-modal spectral generation.
\rev{Neither ingredient relies on astronomy-specific structure: the factorization needs only modalities with private information, and the smoothness penalty only catalogued continuous coordinates; we do not test either outside astronomy.
To our knowledge, FAME is the first stellar foundation model to combine time series, spectra and astrometry across seven modalities at the million-star scale.}
All code is available at \url{https://github.com/IlayMalinyak/FAME}.
\end{abstract}

% !TEX root = ../main.tex
\section{Introduction}\label{sec:intro}

Foundation models have transformed many domains like natural language and
computer vision \citep{Devlin2019_bert, Brown2020_gpt3, Dosovitskiy2021_vit,
Radford2021_clip}, and recently, they have also started to appear in various
scientific domains such as biology, chemistry, earth science, and particle
physics \citep{Lin_2023_ESM, Candido_ESMFold2, Batatia2025_mace,
Price2025_gencast, Bhimji2026_OmniLearn}. Within the scientific landscape,
astrophysics is a promising domain, with large volumes of data spanning diverse
and complex modalities. Indeed, there is a growing line of work in the field of
multimodal learning for astrophysics \citep{Zhang2024_maven, Rhizko2025_astrom3,
Parker2024_astroclip, Kamai2025_desa, Parker2025_aion1}. \rev{These works map their modalities into a single shared latent, by contrastive or
autoregressive objectives, which keeps the information the modalities share
and drops what only one of them carries (\Cref{sec:smoothness}); most combine
two or three modalities}. Specifically, combining all modality types, including
time-domain surveys, and across various noise levels, in a unified and optimal
model, is still an open problem in astrophysics.

Here we present FAME (Factorized Astronomical Multimodal Embeddings), a
foundation model for stellar astrophysics, combining seven modalities from six
large-scale surveys, including time series, spectra, and astrometry. 
% \rev{As such, FAME is the first stellar foundation model to combine time series,
% spectra and astrometry across seven modalities at the million-star scale.}
FAME is a two-step model, with modality-specific encoders, followed by a small
alignment module. This has two advantages: first, it allows modality-specific
inductive biases to be imposed in the first step, without interfering with other
modalities. Second, the small alignment module allows easy fine-tuning for
specific tasks. \rev{Aligning all modalities into one latent has two known failure modes.
The objective keeps only what the modalities share, so information held by a
single modality is discarded \citep{Liang2023_FactorCL,Dufumier2024_CoMM}, and
what they share may be a nuisance rather than the physics
\citep{kamai2026_align_vs_pred}. \lf{We see the first in our own ablations: an unfactorized model is markedly less label-efficient (\Cref{sec:smoothness}).} FAME therefore splits its latent into a shared and a
modality-specific subspace, so that both kinds of information flow through the model.}

We further augment the alignment objective with a physics-informed smoothness
prior. \lf{A cross-modal predictive objective relates only observations of the
same star: the modalities of a star predict one another, and nothing constrains
how distinct stars relate. $\mathcal{L}_{\mathrm{smooth}}$ adds a graph across
stars, whose edges come not from pairing but from
distance in a catalogued physical coordinate space, $(T_{\mathrm{eff}},\log g)$.}
Pretraining is hybrid: survey-derived labels are injected alongside the self-supervised objectives (Section~\ref{sec:model}), so well-measured quantities are reused rather than rediscovered. \lf{To test this choice, we compare it with fully self-supervised pretraining of the same model (FAME-SSL).}
In summary, our concrete contributions are:
\begin{itemize}
    \item A general factorization of the latent space into shared and residual
    streams, which aligns the modalities while preserving what each one holds
    alone. \lf{It makes the representation more label-efficient, and its shared
    space carries the Toeplitz and sinusoidal-mode structure of a representation
    that is approximately translation-equivariant in the stellar parameters.}
    Importantly, this is not unique to astrophysics.

    \item \lf{A graph-Laplacian smoothness term defined in physical-parameter
    space, added to a joint-embedding predictive objective with variance and
    covariance regularization. Its low eigenfunctions are Fourier modes. Without
    factorization the term is essential: it doubles the effective dimension of
    the latent and closes about half of the low-label gap. With factorization
    most of this structure is already present. The term applies to any domain
    with known continuous parameters.}

    \item Evidence that FAME \rev{leads each of four} existing astrophysics foundation
  models under frozen linear probing \rev{\lf{on at least five of seven targets}, and that \lf{the lead is robust to the readout (linear or non-linear for all four, attention-pooled for AION-1;
  \Cref{sec:foundation-comparison,tab:mlp_all})}}. Against
    a fully supervised model, FAME is more label-efficient on the labels absent
    from pretraining. Where a single observational capability defines the label, it recovers that
    label once the surveys carrying the capability are withheld, which a supervised model trained under the same schedule fails to do
    (\Cref{sec:results_hidden}).
\end{itemize}

\section{Related work}\label{sec:related}

\paragraph{Multimodal alignment in astronomy.} Two general families dominate how
heterogeneous modalities get mapped into a shared representation. The first is
joint-embedding alignment: paired observations of the same underlying object are
pulled together in embedding space, either with explicit negatives (as in CLIP
\citep{Radford2021_clip}) or, more recently, without them, using variance and
covariance regularizers to prevent the representation from collapsing (as in
VICReg \citep{Bardes2021_vicreg}). The second is generative, sequence-modeling
alignment: each modality is discretized into tokens from a (shared or
per-modality) vocabulary, and a single transformer is trained with a masked- or
next-token objective over the concatenated multimodal sequence, treating
alignment as a byproduct of predicting one part of the sequence from another.
Existing multimodal foundation models in astronomy fall cleanly into these two
categories. AstroCLIP \citep{Parker2024_astroclip}, AstroM3
\citep{Rhizko2025_astrom3}, and MAVEN \citep{Zhang2024_maven} are explicitly
contrastive, modeled directly on CLIP. \rev{AstroM$^3$ \citep{Rhizko2025_astrom3} aligns photometry, spectra and metadata for $\sim$21{,}000 variable stars, and SpecCLIP
\citep{Zhao2026_specCLIP} aligns LAMOST and \textit{Gaia} XP spectra after
pretraining of each encoder.} DESA \citep{Kamai2025_desa} aligns
\emph{Kepler} and LAMOST with a non-contrastive joint-embedding objective,
without explicit negatives. AION-1 \citep{Parker2025_aion1}, the most direct
comparison point for this work, instead tokenizes its modalities across five
surveys and trains a transformer with a masked-modeling objective over the
resulting token sequences. Similarly, \citet{Leung2024} train a transformer on \emph{Gaia}~XP
with APOGEE labels as a foundation model for stars.

\paragraph{Spectral structure in joint-embedding objectives.} Joint-embedding
methods are spectral methods in disguise: VICReg \citep{Bardes2021_vicreg}, SimCLR \citep{Chen2020_simclr} and Barlow Twins \citep{Zbontar2021BarlowTS} recover
Laplacian eigenmaps \citep{Belkin2003_eigenmaps} and multidimensional scaling
respectively, once the positive-pair relation is read as a graph
\citep{Balestriero2022_spectral}, and the same correspondence underlies deep
spectral clustering \citep{Shaham2018_spectralnet}. The geometry such an
objective produces is a property of that graph. In image self-supervision the
augmentation distributions of distinct samples overlap, so the graph is
connected across samples and the embedding inherits data geometry; improving the
edge set directly is an active lever \citep{Enhancing2025_randomwalk}. Alignment
by exact cross-match has no such connectivity, since positive pairs join
modalities of the same object and nothing else. To our knowledge the
consequences of this for the resulting geometry have not been examined.

\paragraph{Geometry-imposing regularization.} Graph-Laplacian penalties are the
standard tool for imposing continuity on a representation --- manifold
regularization over a neighbour graph \citep{Belkin2006_manifoldreg}, whose
continuum limit is the density-weighted Laplacian of diffusion maps
\citep{Coifman2006_diffusionmaps}, and its use in data fusion and manifold
alignment \citep{Lafon_datafusion,Ham2005_manifoldalignment,Wang_alignemnt} ---
but there the graph is estimated from the data rather than given by catalogued coordinates. Geometry
has also been treated as something to measure rather than impose:
translation-symmetric structure emerges spontaneously in language models from
translation-invariant co-occurrence statistics \citep{Karkada2026_symmetry}. \rev{Labels have also been used to shape contrastive representations, by
weighting pairs with label proximity
\citep{Dufumier2021ContrastiveLW,Tsai2022ConditionalCL,Dufumier2022IntegratingPK}
or by their ranking in label space \citep{Zha2022RankNContrastLC}. There the
prior enters through the pair distribution of a contrastive loss;
$\mathcal{L}_{\mathrm{smooth}}$ makes it explicit as a density-normalized
Laplacian over catalogued coordinates in a non-contrastive objective.}

\paragraph{Shared and private representations.} That only part of a multimodal
representation admits a common basis is long established
\citep{Tucker1958AnIM,Flury1984_commonPrinciples,Eynard2015_jointdiag,Klami2013_factorized,Tsai2018_mfm},
as is posing the recovery of a withheld modality as graph-regularized matrix
completion \citep{Kalofolias2014_mcgraphs,Boyarski2022_sgmc}. \rev{Recent
self-supervised methods learn the split explicitly, defining the unique part
relative to the other modality and enforcing the separation, through
mutual-information bounds \citep{Liang2023_FactorCL}, an independence or
orthogonality constraint \citep{Wang2024_DisentangledSSL,Liu2023_FOCAL}, or
redundancy reduction across modalities \citep{Wang2023_DeCur}; CoMM
\citep{Dufumier2024_CoMM} keeps a single representation. FAME factorizes on
top of frozen, independently pretrained encoders, so the surveys need only
overlap partially, and its residual is defined by reconstruction and catalogue
supervision with no separation enforced\lf{; in our setting, where physical quantities
such as $T_{\mathrm{eff}}$ are carried by several modalities at once,
decorrelating the streams lowers performance (\Cref{tab:ablations})}.} Recent identifiability theory formalizes the
split \citep{Yao2023MultiViewCR}, but treats whatever appears in every view as shared
content, without distinguishing physics from a shared systematic.
% !TEX root = ../main.tex

\section{Data}
\label{sec:data}

\subsection{Stellar data}
\label{sec:data:overview}
\begin{figure}[tb]
\centering
% leak-free combined overview (model_figs/fig_overview_lf.py); old: fig_modalities.pdf + fig_overview.pdf
\includegraphics[width=\linewidth]{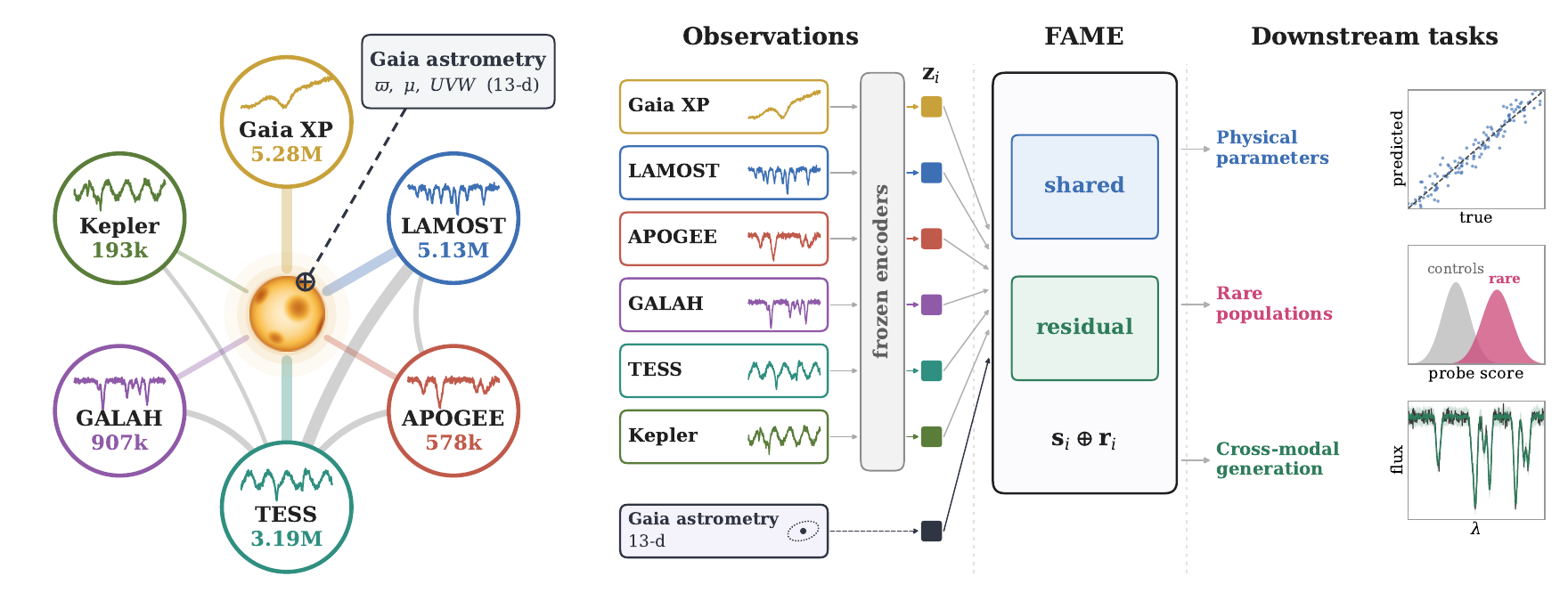}
\caption{\rev{\textbf{Left:} the six surveys and their overlap. Each outer node is a survey with the number of stars it \lf{encodes; the spoke from the centre thickens with the fraction of the cross-matched stars that the survey covers, and a chord between two surveys thickens with the number of stars observed by both (chords are drawn for the five largest overlaps among the surveys other than \emph{Gaia}~XP, which covers nearly every star)}, since every star is cross-matched on \emph{Gaia}~DR3 \texttt{source\_id}. \lf{\emph{Gaia} astrometry ($13$-d) enters as the seventh modality.} \textbf{Right:} each survey has its own encoder, pretrained separately with a self-supervised and a supervised objective (\Cref{sec:encoders}); the alignment module then produces a shared and a residual latent per star (\Cref{sec:alignment}), which \lf{support various astrophysical downstream tasks}.} Stars encoded: \emph{Gaia}~XP $5{,}282{,}319$; LAMOST $5{,}131{,}599$; TESS \lf{$3{,}191{,}226$}; GALAH $906{,}695$; APOGEE $578{,}163$; \emph{Kepler} \lf{$193{,}152$}; astrometry \lf{with full space velocities $1{,}298{,}264$}. Full census in \Cref{tab:crossmatch}.}
\label{fig:overview}
\end{figure}

\rev{Stars are observed mainly in three ways, and each tells a different part of their story.
A \emph{spectrum} is the star's flux as a function of wavelength: a vector of flux values at a grid of wavelengths, in which absorption and emission lines record the temperature,
gravity and chemistry of the stellar atmosphere. Spectroscopic surveys differ in resolution
and wavelength range, so different lines are visible to different instruments.
A \emph{light curve} (photometry) is the star's brightness as a function of time: a
sequence of broad-band flux measurements over weeks to years, in which
periodic dips and modulations record rotation, pulsation, and companions. Photometric surveys differ in cadence, baseline, and instrumental systematics. \emph{Astrometry} is the star's position, motion and
distance (parallax), a vector of a few scalars that places the star in the
Galaxy and, with photometry, fixes its luminosity.
Each survey observes a different set of stars; the cross-match is where
modalities overlap (Figure~\ref{fig:overview}, left). Other data types exist (imaging, radio, x-ray), but are rare for individual stars, and we do not use them here.
We use \textbf{seven modalities from six surveys}: four spectroscopic
(LAMOST low-resolution optical \citep{lamost:survey}, APOGEE near-infrared
\citep{apogee:mission}, GALAH high-resolution optical \citep{galah:mission},
and \textit{Gaia} BP/RP low-resolution spectrophotometry, ``XP''
\citep{gaia:xp}), two photometric time series (\textit{Kepler}
\citep{kepler:mission} and TESS \citep{tess:mission}), and \textit{Gaia}~DR3
astrometry \citep{gaia:dr3}, \lf{a 13-dimensional vector that enters as the seventh modality.} Preprocessing is in Appendix~\ref{sec:preprocessing}.}

\subsection{Labels}
\label{sec:data:labels}
\rev{The quantities we predict are catalogue values derived from the observations
above, with different degrees of difficulty. \emph{Effective temperature}
$T_{\mathrm{eff}}$ (K), \emph{surface gravity} $\log g$ (dex) and
\emph{metallicity} [Fe/H] (dex, iron abundance relative to the Sun) are read
from spectra by standard pipelines and are available for most stars; we call
them \emph{redundant} because several modalities measure them independently. \emph{Rotation
period} $P_{\mathrm{rot}}$ (days) is read from light curves. \emph{Projected
rotation velocity} $v\sin i$ (km\,s$^{-1}$) needs the line broadening that
only high-resolution spectra resolve, and \emph{chromospheric activity}
$\log R'_{\mathrm{HK}}$ needs the Ca\,\textsc{ii}\,H\,\&\,K line cores that
only LAMOST covers in our set; we call these \emph{modality-specific}.
\emph{Age} (Gyr) is measured by no instrument directly and is inferred from theoretical
models (asteroseismology, isochrones, rotation); we assemble it from twelve
catalogues spanning these methods (Appendix~\ref{app:labels}). Age is also \emph{multimodal}: no single modality determines it, but together they constrain it. Age and activity enter no training
objective and are the held-out tests throughout; $T_{\mathrm{eff}}$, $\log g$,
[Fe/H], $P_{\mathrm{rot}}$ and $v\sin i$ (and, for some encoders, abundances and absolute magnitude) are also supervised targets
during encoder pretraining (Section~\ref{sec:model}), a choice we return to
in Section~\ref{sec:foundation-comparison}.}

% !TEX root = ../main.tex
\section{Two-step Multimodal model}\label{sec:model}
FAME is a \lf{$1.0$B-parameter}, two-step model. The first step, which accounts for most of the parameters, is pretraining of \emph{specific-modality encoders}. The second step is a small (\lf{about 8M parameters}), physics-motivated \emph{alignment of modality features}. \rev{Separate encoders have three practical advantages: each survey has far more stars than the cross-match (\Cref{fig:overview}), so each encoder trains on all of its own data rather than only on stars observed by multiple surveys; each architecture can match its data type (spectra and light curves need different inductive biases, \Cref{sec:encoders}); and one encoder can be fine-tuned or replaced without retraining the others.} Pretraining combines self-supervised and supervised objectives, following established practice in astronomy \citep{Walmsley2022_hybrid, Kamai2025_desa}. For each survey we add a supervised loss over the subset of its catalogue labels that the modality can predict, when the label exists ($T_{\rm eff}$, $\log g$, [Fe/H] for the spectroscopic encoders; $P_{\rm rot}$, $\log g$ and absolute magnitude for the light-curve encoders; abundances and $v\sin i$ for GALAH; see Table~\ref{tab:encoders}). This imposes a modality-specific inductive bias and, more importantly, reflects \emph{concept reuse}: the model need not bootstrap all physical knowledge from scratch, but can build on properties already measured well. \lf{Compared with fully self-supervised pretraining, this raises every target, including those absent from pretraining (\Cref{sec:foundation-comparison}).} Two labels, age and chromospheric activity, enter no pretraining objective and serve as the held-out tests throughout.
The choice of self-supervised objective in the modality-specific encoders is meant to be informed and motivated by the differences between spectroscopic and photometric modalities: spectra are less noisy and stochastic and therefore fit reconstruction-based learning. For light curves, strong systematics and the stochastic nature of the signal make joint embedding objectives preferable. This aligns with the findings of \cite{VanAssel2025JE_vs_recon} which showed that joint embedding methods are preferable when nuisance features are strong. Next, we specify the details of each part in the model.       

\subsection{Modality-specific encoders}
\label{sec:encoders}
 
All four spectroscopic modalities (LAMOST, APOGEE, GALAH, Gaia XP)
share one architecture: a 1-D patch transformer trained with masked
reconstruction ($15\%$), plus a supervised head trained with the pinball loss of conformalized quantile regression (CQR; \cite{Romano2019_cqr}): \rev{for quantile level $\tau$ and residual $u=y-\hat q_\tau$, $\ell_\tau(u)=\max(\tau u,(\tau-1)u)$, summed over five levels, so the head predicts an interval rather than a point.} It is applied to the survey's own catalogue parameters ($T_{\mathrm{eff}}$ for all; $\log g$ and [Fe/H] where the survey
provides them; $v\sin i$ and 11 abundances for GALAH), weighted per
star by spectral SNR.\\
\lf{The light-curve encoders use joint-embedding objectives instead, because
light curves are stochastic and carry strong instrumental systematics, which
suits invariance-based learning better than reconstruction
\citep{VanAssel2025JE_vs_recon}, and combine them with a generative
forecasting objective; we call the resulting encoder \emph{GenZ} (generative + $z$).
\textit{Kepler} and TESS share one
architecture. The input is the light curve together with two derived views,
its autocorrelation function (ACF), which exposes periodicity as repeated
peaks, and its Lomb--Scargle periodogram \citep{Lomb1976, Scargle1982}, a
power spectrum for unevenly sampled series. A per-timestep stem feeds two
branches, each a CNN followed by
an AstroConformer \citep{Pan2024_astroconf}: a \emph{physics} branch and an
\emph{instrument} branch \citep{Audenaert2025_causalfm}. The physics branch is
trained with a contrastive loss between two observations of the same star
(two $90$-day windows for \textit{Kepler}, two sectors for TESS), so its pooled
output $z$ (192-d) keeps what persists across observations and drops what is
specific to one; a CQR head on rotation period
\citep{Kamai2026_TheMaunder, Boyle2026_tars, Van-Lane_2025_chronoflow},
$\log g$ and absolute magnitude adds supervision. The generative part is a
small flow-matching \citep{Lipman2023_flow} transformer, trained jointly with the encoder, that forecasts the light curve
(the next $64$ days for \textit{Kepler}, the next $7$ days for TESS) conditioned
on $z$. Because $z$ is always computed from a different window or sector than
the one being forecast, it can help the forecast only through star-level
properties such as rotation, activity and surface gravity, which gives the
encoder a second, label-free training signal. \Cref{tab:genz} compares GenZ with each objective alone. Only the physics embedding $z$
is passed to the alignment; the instrument branch and the forecaster are
discarded.}

\begin{figure}[tb]
\centering
\begin{minipage}{0.55\linewidth}
\includegraphics[width=\linewidth]{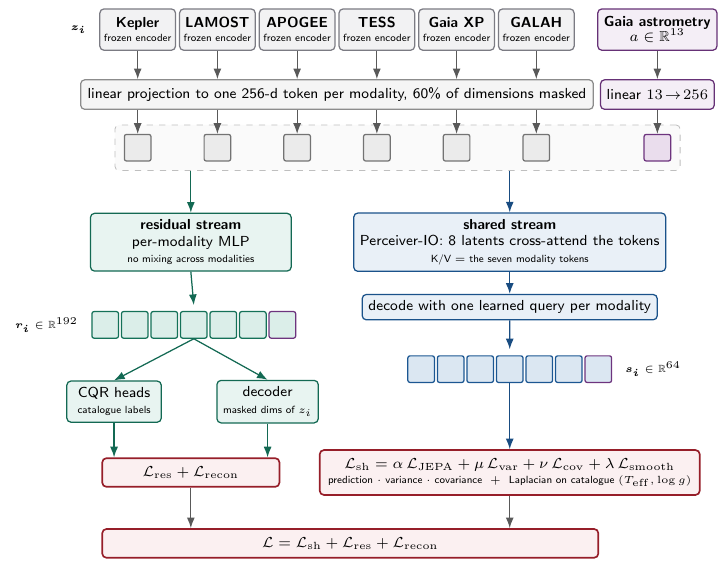}
\end{minipage}
\begin{minipage}{0.44\linewidth}   
\caption{\textbf{The factorized alignment module.} \rev{Each frozen encoder emits
one feature vector $z_i$ per modality; a linear layer projects it to one
256-d token, and $60\%$ of its dimensions are masked. Two branches read the
same tokens. The \emph{residual} stream is a per-modality MLP with no mixing
across modalities, so a star's $r_i$ depends only on its own $z_i$; one head
regresses the modality's catalogue labels ($\mathcal{L}_{\mathrm{res}}$) and
one reconstructs the masked dimensions ($\mathcal{L}_{\mathrm{recon}}$). The
\emph{shared} stream is a Perceiver-IO module that compresses all tokens into
a 64-d shared token per modality, with \textit{Gaia} astrometry as \lf{a
seventh modality}; it is trained with \lf{a joint-embedding predictive (JEPA)
objective with variance and covariance regularization,} plus the smoothness term
$\mathcal{L}_{\mathrm{smooth}}$ \lf{(\Cref{eq:total_loss})}.}}
\label{fig:fame_zoom}
\end{minipage}
\end{figure}

\subsection{Factorized Alignment}
\label{sec:alignment}
We note that classical alignment is not optimal in our case. The framework of
\citet{kamai2026_align_vs_pred} predicts, for a modality pair and label,
whether signal is recoverable by cross-alignment, by cross-prediction, by both,
or by neither. Applied to our modality pairs, no single approach suffices, and
many pairs, particularly for stellar age, fall in the \emph{Neither} regime
(\Cref{fig:phase_diagram}). Moreover, a single shared latent becomes a sharper bottleneck as modalities are added, and joint-embedding methods can collapse onto correlated nuisance features \citep{kamai2026_align_vs_pred}, which in astrophysics arise from shared background objects and systematics.\\
\lf{We address the first problem with the objective and the second with the architecture. A joint-embedding predictive objective combines alignment and prediction: one modality predicts another, as in cross-prediction, but the target is the other modality's latent token and not its raw features, so the model learns the representation in which prediction is easiest and is free to discard what cannot be predicted. What one modality cannot predict from another still carries signal, so we split FAME's latent space into a shared stream, trained with this objective, and a residual stream that keeps modality-specific information.} \rev{The module is trained with
\begin{equation}
\mathcal{L} \;=\; \underbrace{\lf{\alpha\,\mathcal{L}_{\mathrm{JEPA}} + \mu\,\mathcal{L}_{\mathrm{var}} + \nu\,\mathcal{L}_{\mathrm{cov}}} + \lambda\,\mathcal{L}_{\mathrm{smooth}}}_{\text{(shared stream)}}
\;+\; \underbrace{\mathcal{L}_{\mathrm{res}} + \mathcal{L}_{\mathrm{recon}}}_{\text{(residual stream)}},
\label{eq:total_loss}
\end{equation}
\lf{where $\mathcal{L}_{\mathrm{JEPA}}$ is a joint-embedding predictive loss \citep{Assran2023_ijepa}: for every pair of modalities $(i,j)$ observed for a star, a predictor $g_j$ maps the shared token $s_i$ to the token $\bar{s}_j$ that a target copy of the module assigns to modality $j$,
$\mathcal{L}_{\mathrm{JEPA}}=\lVert g_j(s_i)-\mathrm{sg}(\bar{s}_j)\rVert^2$, averaged over both directions and over pairs ($\mathrm{sg}$ is the stop-gradient). The target copy is an exponential moving average of the module (momentum $0.996$ rising to $1$), its tokens are standardized over the batch, and there is one predictor per target modality, shared by all sources. $\mathcal{L}_{\mathrm{var}}$ and $\mathcal{L}_{\mathrm{cov}}$ are the variance and covariance regularizers of \citet{Bardes2021_vicreg}, which keep every shared dimension active and decorrelated,} $\mathcal{L}_{\mathrm{smooth}}$ is the graph penalty defined below, $\mathcal{L}_{\mathrm{res}}$ is the CQR loss of the residual heads on the modality's catalogue labels, and $\mathcal{L}_{\mathrm{recon}}$ is the mean squared error of the residual decoder on the masked dimensions of $z_i$; $\lambda = 1$ throughout, \lf{$\alpha=\mu=25$ and $\nu=1$}.}
The shared stream is a Perceiver-IO module \citep{Jaegle2021_perceiverIO} \rev{(a transformer that cross-attends a variable number of input tokens into a small fixed set of latent vectors)} that
compresses masked modality tokens into a learnable latent code and decodes them,
with one learned query per modality, into \emph{shared tokens}. \lf{\textit{Gaia} astrometry (13 quantities) enters as a seventh modality with its own shared and residual tokens; stars without full kinematics receive imputed values and a flag.} \rev{\lf{The objective of the shared stream is the first group of terms in \Cref{eq:total_loss}.}} As noted in \Cref{sec:intro}, \lf{the prediction term couples only the modalities of one star, so the graph it builds comes from the cross-match alone,} with no edges between distinct stars. \rev{We therefore add $\mathcal{L}_{\mathrm{smooth}}$: stars that are close in catalogue $(T_{\mathrm{eff}},\log g)$ should have similar shared tokens. For every pair of stars in the batch it adds the squared difference of their pooled shared tokens, weighted by how close the two stars are in catalogue coordinates $(T_{\mathrm{eff}},\log g)$, so only catalogue neighbours contribute:}
\begin{equation}\label{eq:smooth}
\mathcal{L}_{\mathrm{smooth}}
= \frac{1}{d_s}\,
\frac{\displaystyle\sum_{(a,b)\in\mathcal{E}}\tilde{w}_{ab}\,
      \lVert \bar{s}_a-\bar{s}_b\rVert^2}
     {\displaystyle\sum_{(a,b)\in\mathcal{E}}\tilde{w}_{ab}},
\quad
w_{ab}=\exp\!\Big(\!-\frac{\lVert c_a-c_b\rVert^2}{2\varepsilon^2}\Big),
\quad
\tilde{w}_{ab}=\frac{w_{ab}}{q_a\,q_b},
\quad
q_a=\hat{p}(c_a),
\end{equation}
where $a\neq b$ index stars within a minibatch, $\bar{s}_a\in\mathbb{R}^{d_s}$
($d_s=64$) is the presence-masked mean
$(\sum_i m_{a,i}\,s_{a,i})/\sum_i m_{a,i}$ of the per-modality shared tokens
($m_{a,i}=1$ if star $a$ has modality $i$),
\rev{$c_a\in[0,1]^2$ is star $a$'s catalogue $(T_{\mathrm{eff}},\log g)$, and $c_b$ is the same for star $b$, each rescaled to $[0,1]$ over the training set so that temperature and gravity have the same range,}
$\mathcal{E}$ retains pairs with $\lVert c_a-c_b\rVert<3\varepsilon$, and
$\hat{p}$ is a Gaussian kernel density estimate of the sampling density,
computed once over the training set. The
$1/d_s$ and the $\sum\tilde{w}_{ab}$ denominator place the term on the scale of
\lf{the prediction term}.\\
\rev{Two choices matter. The kernel width $\varepsilon$ is fixed, not set per batch (\lf{$\varepsilon=0.013$, about $57$\,K and $0.066$\,dex}), so the penalty always acts on the same physical scale. The division by $q_aq_b$, where $q$ is the density of training stars in the $(T_{\mathrm{eff}},\log g)$ plane, removes the effect of that density: without it the penalty would be strongest where the catalogue happens to have most stars; with it, it approximates a uniform smoothness penalty over the plane (the $\alpha=1$ normalisation of \citet{Coifman2006_diffusionmaps}, whose continuum limit is the unweighted Dirichlet energy $\int\lVert\nabla_c s\rVert^2\,dc$). \lf{The variance and covariance terms} are averaged over the batch and are reweighted by $1/q_a$ for the same reason; \lf{the prediction term} compares modalities of one star and needs no reweighting. The ablation in \Cref{sec:smoothness} removes both the Laplacian and this reweighting.}\\
In the residual stream, the masked $z_i$ are projected to a lower dimension and sent to two predictors: a supervision MLP for labels that a modality was pretrained on ($\mathcal{L}_{\mathrm{res}}$), and a decoder that reconstructs the masked features ($\mathcal{L}_{\mathrm{recon}}$). We impose no orthogonality constraint between the streams, because some stellar parameters are inherently redundant: $T_{\mathrm{eff}}$ can be read from a single instrument yet correlates with everything the others see, and it serves as a label in the residual stream and as a coordinate in the shared one.
Decorrelating the streams would oppose both roles\lf{, and it lowers every probe (\Cref{tab:ablations})}.
\Cref{fig:fame_zoom} shows the module; training details are in
\Cref{sec:training}.
% !TEX root = ../main.tex
\section{results}\label{sec:results}
\rev{We evaluate FAME in five steps. Section~\ref{sec:smoothness} isolates \lf{the two design choices of the alignment module, the factorization into shared and residual streams and
$\mathcal{L}_{\mathrm{smooth}}$: the geometry of the shared tokens and what each choice adds
under probing} (all ablations in \Cref{app:ablations}).
Section~\ref{sec:foundation-comparison} compares FAME with four existing astrophysics
foundation models. Section~\ref{sec:results_hidden} withholds the survey
that carries a label and asks whether FAME still recovers it.
Section~\ref{sec:anomaly} tests whether the residual stream keeps what makes
rare populations peculiar, and Section~\ref{sec:generation} generates spectra
from the latent. Unless stated, all probes are frozen ridge regressions on
test stars \lf{unseen by every FAME component, encoders and alignment module} (Appendix~\ref{sec:evaluation}).}

\subsection{\lf{Factorization and the role of $\mathcal{L}_{\rm{smooth}}$}}
\label{sec:smoothness}
\begin{figure}[tb]
\centering
\includegraphics[width=0.85\linewidth]{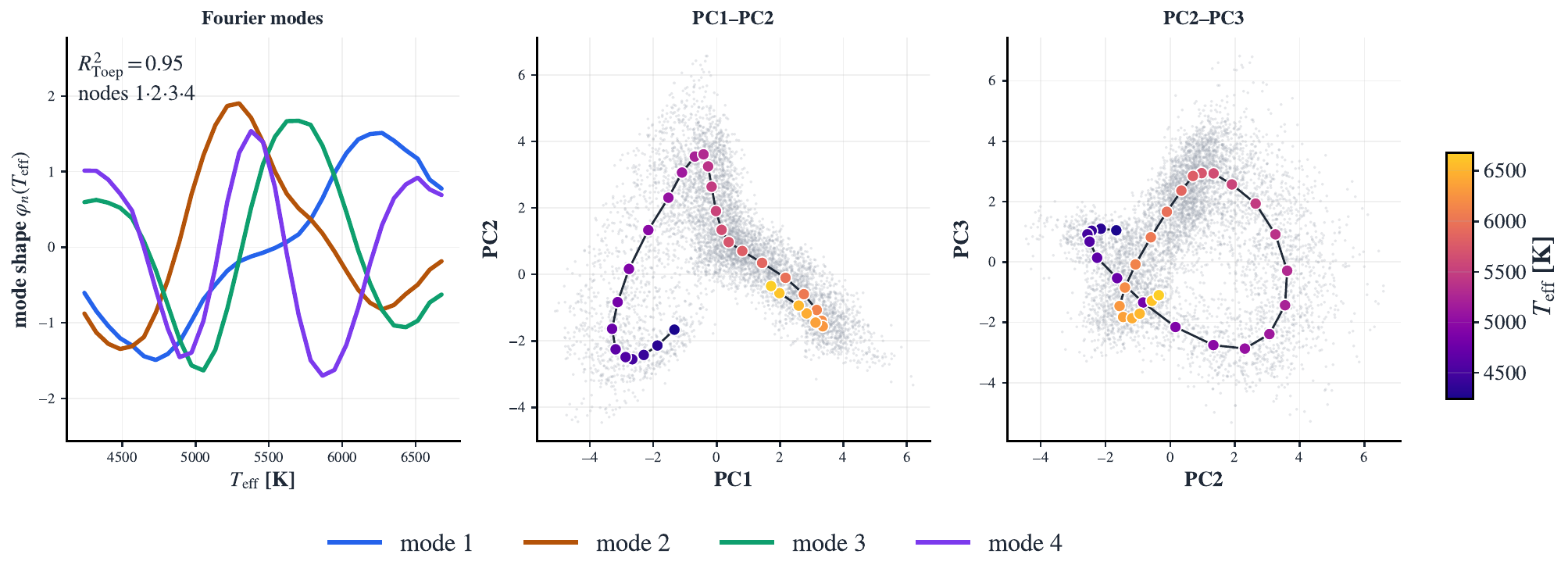}
\caption{\lf{Fourier geometry of FAME's shared tokens. Left: the Gram-matrix eigenmodes are sinusoids in $T_{\rm{eff}}$ whose node count matches the mode index. Middle and right: the principal-component pairs trace the curves \citet{Karkada2026_symmetry} predict for a translation-symmetric representation. Comparisons with the ablations are in \Cref{app:ablations}.}}
\label{fig:symmetry}
\end{figure}

\begin{figure}[tb]
    \centering
    \includegraphics[width=\linewidth]{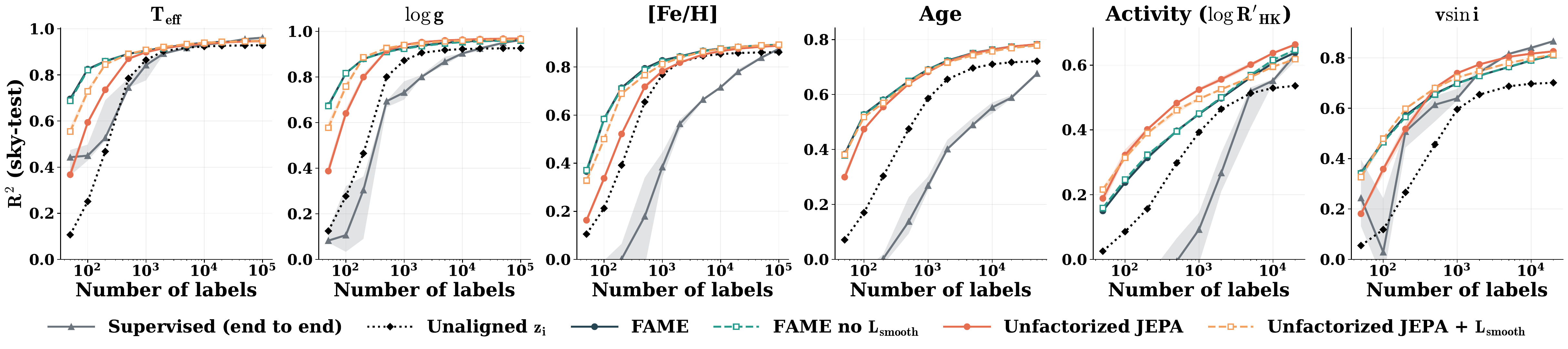}
    \caption{\lf{Linear probing of the full latent space (shared and residual, 1{,}792 dimensions) against label budget, on test stars unseen by every FAME component. Lines are means over three training seeds and bands their range; for the supervised model, the median and range of three label draws. Factorized models (FAME, with or without $\mathcal{L}_{\rm{smooth}}$) are the most label-efficient, and every aligned model is above the unaligned features $z_i$.}}
    \label{fig:probe_full}
\end{figure}

\lf{We compare FAME with three ablations trained on the same data: FAME without $\mathcal{L}_{\mathrm{smooth}}$, an unfactorized model (a single latent, width-matched to FAME, trained with the same JEPA objective and regularizers), and the unfactorized model with $\mathcal{L}_{\mathrm{smooth}}$. All report means over three training seeds (Appendix~\ref{app:ablations}).}\\
\textbf{\lf{The shared tokens have a Fourier geometry.}}
\rev{We ask what structure \lf{the training} leaves in the shared
tokens. Binning test stars by $T_{\mathrm{eff}}$ and averaging their pooled shared
tokens per bin gives one vector per bin; the Gram matrix of these vectors says
how similar the shared token is at any two temperatures. If the shared token depended only on
the temperature \emph{difference} (translation symmetry), this matrix would
be Toeplitz and its eigenvectors would be sinusoids in $T_{\mathrm{eff}}$
\citep{Karkada2026_symmetry}. We measure both: $R^2_{\mathrm{Toep}}$, the
fraction of the Gram matrix explained by its best Toeplitz approximation, and
the eigenvectors themselves.} \lf{In FAME,
$R^2_{\mathrm{Toep}} = 0.95 \pm 0.01$ and the first four eigenvectors are
sinusoids whose number of nodes equals the mode index
(\Cref{fig:symmetry}, left); successive principal-component pairs trace
curves along which $T_{\mathrm{eff}}$ runs monotonically (middle
and right). This geometry comes mostly from factorization: without $\mathcal{L}_{\mathrm{smooth}}$, $R^2_{\mathrm{Toep}}$ is unchanged ($0.95 \pm 0.01$), while the unfactorized model reaches $0.84 \pm 0.01$ without $\mathcal{L}_{\mathrm{smooth}}$ and $0.82 \pm 0.01$ with it (\Cref{app:ablations}). For $\log g$ the geometry is weaker, and $\mathcal{L}_{\mathrm{smooth}}$ adds a small amount on the spectroscopic tokens (LAMOST $0.93$ against $0.92$, GALAH $0.89$ against $0.87$).}\\
\textbf{\lf{What $\mathcal{L}_{\rm{smooth}}$ does.}}
\lf{In the continuum limit $\mathcal{L}_{\mathrm{smooth}}$ is a Dirichlet energy on the
parameter plane, whose minimisers under the variance constraint are
the low eigenfunctions of the Laplacian, i.e.\ Fourier modes
(Appendix~\ref{app:fourier}). Its effect depends on the architecture. Without factorization it is essential: it raises the participation ratio of the latent from 15 to 35 and closes about half of the low-label gap to FAME ($T_{\mathrm{eff}}$ at 50 labels: $0.37$ to $0.56$, \Cref{fig:probe_full}). With factorization most of this is already in place. The term still lowers the energy of the stellar-parameter graph ($0.48$ to $0.39$ of its shuffled value), mostly in the dense regions of the HR diagram, but probes do not change: a graph in $T_{\mathrm{eff}}$ and $\log g$ ignores similarities that the surveys share beyond these two parameters.}\\
\textbf{\lf{Factorization gives label efficiency.}}
\lf{\Cref{fig:probe_full} probes the full latent (shared and residual) against label budget and adds two references: the unaligned pre-trained features $z_i$ and a supervised model (a 21M-parameter multi-branch transformer) trained end-to-end from scratch on the raw inputs. Every aligned model is above the unaligned features on every label at every budget, so alignment itself helps. Factorization helps most when labels are few: at 50 labels FAME reaches $0.70$, $0.68$ and $0.37$ on $T_{\mathrm{eff}}$, $\log g$ and [Fe/H], against $0.37$, $0.39$ and $0.16$ for the unfactorized model. The gap closes between 500 and 5{,}000 labels.}\\
\lf{Against the supervised model, FAME leads at every budget on [Fe/H], age and activity, the last two being absent from pretraining. On $T_{\mathrm{eff}}$ and $\log g$ it leads at small budgets, and the two are level within $0.015$ at the top budgets; on $v\sin i$ the supervised model leads from 5{,}000 labels.} \Cref{sec:results_hidden} turns this around: with the
surveys carrying that capability withheld, FAME recovers these same
\emph{modality-specific} labels better than any surviving
modality, and far better than a supervised model trained under the
same modality-dropout schedule.

\subsection{Comparison with other foundation models}
\label{sec:foundation-comparison}
We compare FAME against \rev{four} existing models: AION-1 \citep{Parker2025_aion1}, a
general-purpose omnimodal foundation model for astronomy; the stellar
transformer of \citet{Leung2024}, trained on \emph{Gaia}~XP with APOGEE labels; \rev{SpecCLIP \citep{Zhao2026_specCLIP}, a LAMOST--\textit{Gaia} XP multimodal model;} and DESA \citep{Kamai2025_desa}, a Kepler--LAMOST multimodal model. \lf{All
comparisons use a frozen probe on identical stars and identical target definitions, scored with $R^2$ on test stars from sky regions that no FAME component, encoder or alignment module, has seen. Age and activity (bold) enter no objective of any model. To test the effect of hybrid pretraining, we also trained FAME-SSL, pretrained in a fully self-supervised way.
\Cref{tab:aion} compares with AION-1. Under ridge FAME leads on five of seven targets, by $0.04$ to $0.35$, and trails by $0.01$ on $T_{\rm eff}$ and $\log g$; under attention pooling and an MLP probe it leads on all seven. FAME-SSL still leads the best AION model on rotation period, $v\sin i$ and activity, is level on age, and trails on [Fe/H], $T_{\rm eff}$ and $\log g$. Giving both models $T_{\mathrm{eff}}$, $\log g$ and [Fe/H] as probe inputs (\Cref{tab:fair}) leaves the margins on age and activity nearly unchanged ($+0.06$ and $+0.17$ with the labels): FAME's advantage is information these labels do not contain, drawn from its additional modalities.
AION-1 with all its inputs scores below AION-gaia on every target, an artifact of encoding Legacy Survey images from outside its pretraining selection in the same pass (\Cref{tab:aion_separate}), so AION-gaia is its fair row. AION-gaia beats FAME-gaia (\textit{Gaia} XP and astrometry) on all seven targets (its
\textit{Gaia} block also ingests position and fluxes); only with all
its surveys does FAME come out ahead. FAME's advantage is multimodality, not a
better single-survey encoder.
The comparison with \citet{Leung2024}, given its native photometric and
parallax inputs, shows the same pattern (\Cref{tab:leungbovy}): restricted to
\emph{Gaia} the two are close on the held-out labels (age $0.63$ vs.\ $0.63$,
activity $0.35$ vs.\ $0.34$), and with all modalities FAME reaches $0.77$ and $0.64$.
SpecCLIP, pretrained without labels and given the same LAMOST and \textit{Gaia} XP inputs, is behind FAME on $T_{\rm eff}$, $\log g$ and [Fe/H], level on age, and ahead on rotation period, activity and $v\sin i$; FAME with all surveys leads on six of seven targets and is $0.02$ behind on activity, the label LAMOST spectra measure directly (\Cref{tab:specclip}).
\Cref{tab:desa} compares FAME with DESA, the closest model in domain ($v\sin i$ has fewer than 300 stars unseen by both
and is omitted): FAME wins on every label, by $0.24$ on age ($0.62$ vs.\ $0.38$). Against DESA, itself pretrained with labels ($T_{\rm eff}$, $\log g$, [Fe/H] and rotation period) and reading the same Kepler light curves, FAME-SSL is level on age and behind on rotation. Hybrid pretraining raises every target over FAME-SSL, including age ($+0.08$) and activity ($+0.06$), which enter no objective.}

\begin{table}[tb]
\centering
\caption{\lf{$R^2$ of FAME vs.\ AION-1 (large, its best size; \Cref{tab:aion_sizes}) under a frozen ridge probe, on test stars
unseen by every FAME component.
Bold targets (activity, age): labels that enter no
pretraining objective of either model, the like-for-like comparison.
Mean over 3 probe seeds and 5 training subsamples (fixed test fold); FAME ridge and MLP columns are also averaged over 3 training seeds (s.d.\ $\le 0.008$).
Right of the ridge block: FAME against AION-gaia on the same stars under a
learned attention-pooling readout and an MLP probe (protocol in \Cref{tab:fair}). Bold: best per row within each readout. FAME-SSL: FAME pretrained without labels (one training seed).}}
\label{tab:aion}
\scriptsize
\setlength{\tabcolsep}{2.5pt}
\begin{tabular}{l ccccc cc cc}
\toprule
 & \multicolumn{5}{c}{ridge} & \multicolumn{2}{c}{attention pooling} & \multicolumn{2}{c}{MLP} \\
\cmidrule(lr){2-6}\cmidrule(lr){7-8}\cmidrule(lr){9-10}
target & FAME & \lf{FAME-SSL} & AION & FAME-gaia & AION-gaia & FAME & AION-gaia & FAME & AION-gaia \\
\midrule
\textbf{activity} & \lf{$\mathbf{0.637}$} & \lf{0.575} & \lf{0.358} & \lf{0.346} & \lf{0.450} & \lf{$\mathbf{0.582}$} & \lf{0.463} & \lf{$\mathbf{0.558}$} & \lf{0.437} \\
$\log P_{\rm rot}$ & \lf{$\mathbf{0.804}$} & \lf{0.733} & \lf{0.402} & \lf{0.310} & \lf{0.456} & \lf{$\mathbf{0.801}$} & \lf{0.458} & \lf{$\mathbf{0.812}$} & \lf{0.446} \\
$v\sin i$ & \lf{$\mathbf{0.807}$} & \lf{0.753} & \lf{0.583} & \lf{0.528} & \lf{0.659} & \lf{$\mathbf{0.802}$} & \lf{0.670} & \lf{$\mathbf{0.832}$} & \lf{0.641} \\
{[Fe/H]} & \lf{$\mathbf{0.893}$} & \lf{0.726} & \lf{0.809} & \lf{0.672} & \lf{0.852} & \lf{$\mathbf{0.933}$} & \lf{0.863} & \lf{$\mathbf{0.938}$} & \lf{0.847} \\
\textbf{age} & \lf{$\mathbf{0.768}$} & \lf{0.692} & \lf{0.642} & \lf{0.630} & \lf{0.695} & \lf{$\mathbf{0.777}$} & \lf{0.713} & \lf{$\mathbf{0.814}$} & \lf{0.720} \\
$T_{\rm eff}$ & \lf{0.960} & \lf{0.927} & \lf{0.965} & \lf{0.923} & \lf{$\mathbf{0.971}$} & \lf{$\mathbf{0.989}$} & \lf{0.972} & \lf{$\mathbf{0.990}$} & \lf{0.972} \\
$\log g$ & \lf{0.963} & \lf{0.938} & \lf{0.961} & \lf{0.943} & \lf{$\mathbf{0.969}$} & \lf{$\mathbf{0.979}$} & \lf{0.969} & \lf{$\mathbf{0.984}$} & \lf{0.971} \\
\bottomrule
\end{tabular}
\end{table}

\begin{table}[tb]
\begin{minipage}[b]{0.42\textwidth}
\centering
\caption{\lf{$R^2$ of FAME vs.\ DESA on Kepler$\times$LAMOST test stars unseen by DESA
and by every FAME component (mean over 3 probe seeds).
\emph{K+L} restricts FAME to DESA's two surveys; FAME-SSL (all surveys) is pretrained without labels. Bold labels enter no pretraining objective. Activity has 311 stars and a seed spread of up to 0.4.}}
\label{tab:desa}
\footnotesize
\setlength{\tabcolsep}{3pt}
\begin{tabular}{lcccc}
\toprule
 & & \multicolumn{3}{c}{FAME} \\
\cmidrule(lr){3-5}
target & DESA & K+L & full & \lf{SSL} \\
\midrule
$T_{\mathrm{eff}}$ & \lf{0.948} & \lf{0.981} & \lf{$\mathbf{0.986}$} & \lf{0.954} \\
$\log g$           & \lf{0.974} & \lf{0.978} & \lf{$\mathbf{0.981}$} & \lf{0.948} \\
{[Fe/H]}           & \lf{0.923} & \lf{0.934} & \lf{$\mathbf{0.938}$} & \lf{0.741} \\
\textbf{age}       & \lf{0.377} & \lf{$\mathbf{0.616}$} & \lf{$\mathbf{0.616}$} & \lf{0.416} \\
\lf{$\log P_{\rm rot}$} & \lf{0.702} & \lf{$\mathbf{0.786}$} & \lf{0.723} & \lf{0.507} \\
\lf{\textbf{activity}}  & \lf{0.018} & \lf{$\mathbf{0.292}$} & \lf{0.210} & \lf{0.224} \\
\bottomrule
\end{tabular}
\end{minipage}%
\hfill
\begin{minipage}[b]{0.55\textwidth}
\centering
\caption{\lf{Supervised baseline vs.\ FAME under modality withholding on the same test stars ($n=43{,}387$ activity, $33{,}130$ $v\sin i$; mean of 3 seeds). Same dropout schedule; \emph{withheld} removes LAMOST, or APOGEE and GALAH, from every test star.}}
\label{tab:supervised_mdrop}
\footnotesize
\begin{tabular}{lcccc}
\toprule
& \multicolumn{2}{c}{Activity} & \multicolumn{2}{c}{$v\sin i$} \\
\cmidrule(lr){2-3}\cmidrule(lr){4-5}
& full & withheld & full & withheld \\
\midrule
Supervised & \lf{0.750} & \lf{0.082}          & \lf{0.914} & \lf{0.163} \\
FAME       & \lf{0.739} & \lf{\textbf{0.533}} & \lf{0.895} & \lf{\textbf{0.622}} \\
\bottomrule
\end{tabular}
\end{minipage}
\end{table}

\subsection{Cross-modal prediction}
\label{sec:results_hidden}
\rev{Activity needs the Ca\,\textsc{ii} H\,\&\,K cores, which only LAMOST covers;
$v\sin i$ needs the line broadening that only APOGEE and GALAH resolve. These
are the labels where supervision is competitive with all modalities present
(\Cref{sec:smoothness}). We fine-tune FAME with modality dropout
(label-bearing surveys masked in 50\% of training samples) and withhold those surveys from every test star.}\\
\textbf{Recovery.} \lf{With the label-bearing survey hidden from every test star, fine-tuned FAME retains $R^2=0.533$ (activity) and $0.622$ ($v\sin i$): ahead of every remaining single survey (best TESS, $0.385$, and \emph{Gaia}~XP, $0.547$), though below the survey that measures the label (\Cref{tab:crossmodal}).}\\
\textbf{Against a supervised model under the same schedule.}
\Cref{tab:supervised_mdrop} repeats the experiment with \rev{the supervised
model of \Cref{sec:smoothness} under the same schedule, data and test stars}. At full input it
is \lf{slightly ahead ($0.75$ vs.\ $0.74$ on activity, $0.91$ vs.\ $0.90$ on $v\sin i$);
withheld, it retains $R^2=0.08$ and $0.16$ against FAME's $0.53$ and
$0.62$. Even a ridge probe on the complete frozen latent, with no fine-tuning, reaches $0.30$ on withheld $v\sin i$.} \rev{The supervised baseline is not worse at the task but at missing data:} \rev{the pretrained representation, not the schedule, carries the capability.}

\subsection{Rare populations in the residual stream}
\label{sec:anomaly}
\rev{By design, peculiarity should survive in the residual stream.} \lf{We test this on five known-peculiar populations
\citep{Norfolk2019_sprocess, 2Gao2024_tess_var, galah:dr4}, each scored
against controls matched on
$(T_{\mathrm{eff}},\log g,\mathrm{[Fe/H]},M_G,\varpi)$ and on modality
signature, on test stars from the held-out sky regions. A cross-validated linear probe on the residual features is better on average than the same probe on the shared features (\Cref{tab:anomaly}, mean $+0.06$ AUC; intervals in Appendix~\ref{app:anomaly_ci}), and is at the level of the unaligned encoder features $z_i$ (equal on three of the five populations, behind by $0.02$ and $0.08$ on the other two) despite being $26\times$ more compact ($192$ vs.\ $4{,}992$ dimensions): the peculiarity the encoders capture is preserved in
the residual and partly lost in the modality-agnostic stream, as the design intends (population analysis, not label-free anomaly detection).}

% \begin{table}[t]
% \centering
% \caption{\rev{Rare populations in the residual stream: cross-validated linear-probe AUC of six known-peculiar populations against controls matched on $(T_{\mathrm{eff}},\log g,\mathrm{[Fe/H]},M_G,\varpi)$ and on modality signature, on stars unseen by the alignment module. Same stars and folds for all columns; each feature block is reduced to 64 principal components fitted on the training folds. Bootstrap 95\% intervals over test stars are in Appendix~\ref{app:anomaly_ci}.}}
% \label{tab:anomaly}
% \begin{tabular}{lrccc}
% \toprule
% Population & $n$ & shared & residual & $z_i$ \\
% \midrule
% s-process (Ba/Sr)        & 322 & 0.56 & \textbf{0.72} & 0.69 \\
% GCAS ($\gamma$\,Cas/Be)  & 163 & 0.60 & \textbf{0.70} & 0.65 \\
% DSCT ($\delta$\,Scuti)   & 105 & 0.55 & \textbf{0.80} & 0.76 \\
% ECL (eclipsing)          & 428 & 0.70 & \textbf{0.91} & 0.88 \\
% RR\,Lyrae                &  46 & 0.79 & 0.95 & \textbf{0.98} \\
% Li-rich giants           & 256 & 0.76 & 0.90 & \textbf{0.95} \\
% \bottomrule
% \end{tabular}
% \end{table}

\begin{figure}[tb]
\centering
\begin{minipage}[c]{0.55\linewidth}
\centering
\includegraphics[width=\linewidth]{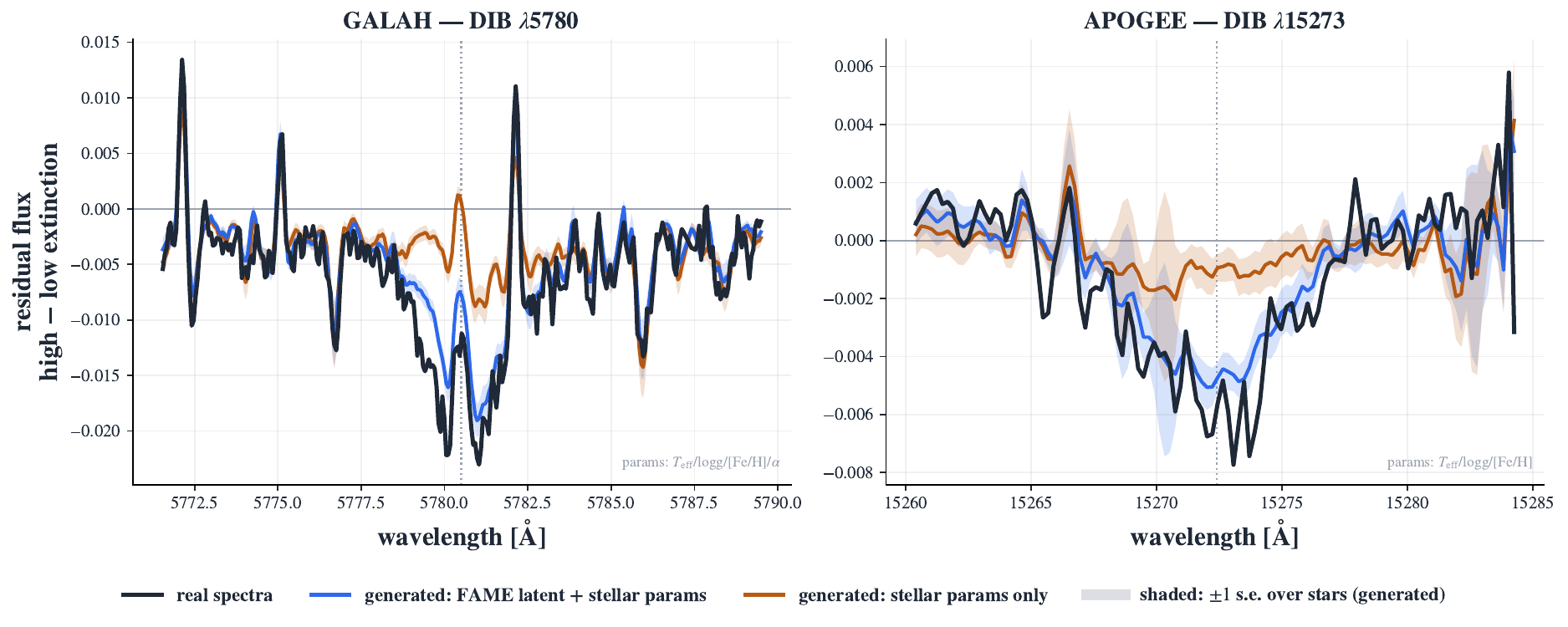}
\end{minipage}\hfill
\begin{minipage}[c]{0.42\linewidth}
\caption{Diffuse interstellar band in generated spectra. Blue: flow-matching model conditioned on stellar parameters and FAME's latent (label survey excluded); brown: the same model conditioned on parameters alone; black: real spectrum. Only the latent-conditioned model recovers the band.}
\label{fig:flow_dust}
\end{minipage}
\end{figure}

\subsection{Cross-modal generation}
\label{sec:generation}

\rev{Finally, a flow-matching model \citep{Lipman2023_flow} conditioned on FAME's latent
tokens and ($T_{\mathrm{eff}}$, $\log g$, [Fe/H]) generates APOGEE or GALAH
spectra for \lf{test stars from the held-out sky regions} with that survey withheld
(\Cref{fig:flow_example_galah,fig:flow_example_apogee}). Over a capacity-matched baseline
conditioned on the parameters alone \lf{the latent lowers the RMSE by $1$--$4\%$; it also reproduces the diffuse
interstellar band (\Cref{fig:flow_dust}), absent from the parameters-only baseline: the latent carries \textit{Gaia} extinction.}}
 
% \begin{figure}[tb]
%   \centering
%   \begin{minipage}{0.60\linewidth}
%   \includegraphics[width=\linewidth]{final_figs/fig_flow_dust.pdf}      
%   \end{minipage}
%   \begin{minipage}{0.39\linewidth}
%   \caption{Diffuse interstellar band in generated spectra. Blue:
%   flow-matching model conditioned on stellar parameters and FAME's
%   latent (label survey excluded); brown: the same model conditioned on
%   parameters alone; black: real spectrum. Only the latent-conditioned
%   model recovers the band.}
%   \label{fig:flow_dust} 
%   \end{minipage}
% \end{figure}

% !TEX root = ../main.tex
\section{Conclusions}\label{sec:conclusions}
\lf{How modalities are fused matters: under joint-embedding
alignment, a factorized latent is more label-efficient than a single shared one.
The factorization also accounts for most of the Fourier geometry of the shared
space; the smoothness prior matters most without it.} Under frozen probing, the representation leads \rev{four}
astrophysics foundation models and is more label-efficient than a
supervised baseline on labels absent from pretraining, \lf{with age and activity margins that do not depend on the encoders' training labels.} \rev{With a label's surveys withheld, FAME recovers the label
and a supervised model does not.} \lf{Its advantages lie in frozen probing and missing data, not in end-to-end fine-tuning.} \lf{Combining what each survey measures best, FAME leads every stellar foundation model we compared on most targets: a new state of the art for multimodal stellar representation.}

\subsection*{AI use statement}

In this work, we used generative AI tools for code generation, creation of scientific figures, suggesting experimental parameters, and drafting parts of the paper.
We have not used generative AI tools for data generation and interpretation of results.
We have reviewed all AI-assisted work. LLM-generated code was verified and tested for correctness by the main author. We take responsibility for the final content of this work,
including text, claims, or artifacts produced with the aid of generative AI.

\subsection*{Reproducibility Statement}
All data are public survey products; Appendix~\ref{sec:preprocessing} lists each survey's release, the selection cuts, and the preprocessing applied to every modality, and Appendix~\ref{sec:data:crossmatch} describes the cross-match on \emph{Gaia} DR3 \texttt{source\_id} with the resulting census (Table~\ref{tab:crossmatch}). The age label construction, including the catalogue priority order and quality cuts, is given in Appendix~\ref{app:labels}. Encoder architectures, parameter counts, and pretraining heads are in Table~\ref{tab:encoders}; the alignment objective is specified by Equations~\ref{eq:total_loss}, and~\ref{eq:smooth}, and Section~\ref{sec:alignment}, with the training subset, loss weights, bandwidth, optimizer settings and compute in Appendix~\ref{sec:training}. Appendix~\ref{sec:evaluation} gives the evaluation protocol: which stars each test set excludes, the probe, and what the reported spreads measure. Encoders are single training runs; \lf{the alignment modules of FAME and its main ablations (\Cref{sec:smoothness}) were trained with three seeds} (Appendix~\ref{app:ablations}); other ablation arms are single runs. Code for the alignment module, the probing and withholding experiments, and the frozen encoder weights will be released upon publication.

\subsubsection*{Acknowledgments}
IK is supported by the Azrieli Graduate Studies Fellowship. This research was made possible through a GPU compute resource grant funded by the Association of University Heads, the Council for Higher Education, and the AI Research Compute Center (AIRCC).

% \clearpage
\bibliographystyle{unsrtnat}
\bibliography{main}
% \newpage
% !TEX root = ../main.tex
\section{appendix}\label{sec:appendix}

\subsection{Data and preprocessing}\label{sec:preprocessing}
\paragraph{\textit{Kepler}.} The \textit{Kepler} mission
\citep{kepler:mission} monitored a single $\sim$115\,deg$^2$ field in Cygnus--Lyra
for four years at $30$-minute (long) cadence, delivering the highest-precision,
longest-baseline optical photometry available for main-sequence stars. We use
the long-cadence PDCSAP light curves \citep{kepler:dr} on their native,
uniform $48$\,samples\,day$^{-1}$ grid, \lf{with missing cadences filled by linear interpolation, quarters concatenated and no rebinning,
cut into $90$-day windows ($4409$ points).} Each window is lightly smoothed
(Savitzky--Golay, $\sim$0.5\,d) and expanded into six channels: standardized
flux, median-normalized flux, two activity-amplitude envelopes (a slow envelope
on a $6\,P_{\mathrm{ref}}$ window and a high-passed one on a
$1\,P_{\mathrm{ref}}$ window), the autocorrelation function \citep[ACF,][]{McQuillan2013_acf}, and the
Lomb--Scargle periodogram \citep[LS,][]{Lomb1976,Scargle1982}. The reference
period $P_{\mathrm{ref}}$ only sets the envelope windows; it is a flux-derived
estimate from an earlier four-channel stage of the model, available for every star and never taken from a
catalogue. \lf{The sample is $197{,}430$ stars, of which $153{,}024$ fall on the training side of the sky split (\Cref{sec:evaluation}). The encoder trains on the $143{,}891$ of these with at least two windows; $8{,}894$ shorter stars train the forecaster only.}

\paragraph{TESS.} TESS \citep{tess:mission} trades \textit{Kepler}'s depth for
sky coverage, observing nearly the full sky in $\sim$27-day sectors at
multiple cadences. We use light curves from the
Quick-Look Pipeline \citep{tess:qlp} \lf{(SAP flux)}, restricted to $T_{\mathrm{mag}} < 16$. \lf{The encoder and its contrastive loss train on the $1{,}187{,}171$ training-side stars observed in more than one sector; the forecaster additionally trains on $1{,}382{,}823$ single-sector stars.} Each light curve is resampled to a
$30$-minute grid and truncated to $1000$ points in four channels: standardized
flux, median-filtered flux, ACF, and LS. These are the same channels as in \emph{Kepler}, but without the activity envelopes, as the sectors are too short for them. Compared to \emph{Kepler}, TESS
has a wider coverage
(\lf{$3{,}191{,}226$} encoded stars) but a shorter per-sector baseline, larger pixels ($21''$ vs.\ $4''$), and is generally noisier.

\paragraph{LAMOST.} LAMOST \citep{lamost:survey} is a $4$-m telescope with $4000$ fibers, conducting the largest optical
spectroscopic survey of the northern sky. We use low-resolution
($R\!\sim\!1800$) spectra from Data Release~8, continuum-normalized and
resampled onto a common $4096$-point wavelength grid. Its combination of scale
($5.1$M spectra) and northern footprint makes LAMOST the dominant spectroscopic
partner for both \textit{Kepler} and TESS.

\paragraph{APOGEE.} APOGEE \citep{apogee:mission} is a high-resolution
($R\!\sim\!22{,}500$) $H$-band spectrograph. Working in the near-infrared lets
it observe through dust into the Galactic plane and bulge, and it targets
predominantly giants, a population complementary to the dwarf-dominated
\textit{Kepler} and GALAH samples. We use the continuum-normalized combined
spectra from \citet{apogee:dr}, resampled to $8576$ points.

\paragraph{GALAH.} GALAH \citep{galah:mission} is a high-resolution
($R\!\sim\!28{,}000$) southern optical survey using the HERMES spectrograph on
the Anglo-Australian Telescope, designed for Galactic archaeology and
delivering up to $\sim$30 elemental abundances per star. We use the
continuum-normalized spectra of \citet{galah:dr4} over $4700$--$7900$\,\AA,
concatenated across the four HERMES arms onto a $14{,}420$-point grid, and learn, in addition to basic stellar parameters and $v\sin i$, $11$ elemental abundances ($[\mathrm{Mg/Fe}]$, $[\mathrm{Si/Fe}]$, $[\mathrm{Ca/Fe}]$, $[\mathrm{Ti/Fe}]$,
  $[\mathrm{Na/Fe}]$, $[\mathrm{Al/Fe}]$, $[\mathrm{Mn/Fe}]$, $[\mathrm{Ni/Fe}]$,
  $[\mathrm{Cr/Fe}]$, $[\mathrm{Ba/Fe}]$, $[\mathrm{Y/Fe}]$). GALAH's
southern footprint is disjoint from \textit{Kepler}'s.

\paragraph{\textit{Gaia}.} \textit{Gaia} \citep{gaia:mission} provides
all-sky astrometry and low-resolution spectrophotometry, and serves here as the
universal hub. We use two products from DR3 \citep{gaia:dr3}: (i) The BP/RP
(XP) \emph{sampled} spectra \citep{gaia:xp}: $340$ flux points spanning
$330$--$1050$\,nm, scaled per-spectrum with a robust (median/IQR) scaler and
deliberately \emph{not} continuum-normalized, so that the absolute
spectral-energy-distribution shape, which carries temperature and
extinction information, is preserved. (ii) A 13-dimensional \lf{astrometry vector, which enters the alignment as a seventh modality}:
parallax with its error and signal-to-noise, the two proper motions, the $G$
magnitude, RUWE and astrometric excess noise (log-scaled), the $UVW$ space
velocities derived with the radial velocity via the transformation of
\citet{JohnsonSoderblom1987}, their total $\sigma$, and a flag marking stars
with valid kinematics. Missing entries are imputed with the training median and
all components are standardized with training statistics; a star without an
\lf{astrometry} row receives the training mean.

\subsection{Cross-match}
\label{sec:data:crossmatch}

All surveys are cross-matched onto a common star identity keyed by the
\textit{Gaia}~DR3 \texttt{source\_id}.
\lf{The cross-match retains every star with at least two encoded modalities, counting
\textit{Gaia}~XP as one: 1{,}381{,}527 unique stars. Repeat observations of a star by the
same survey are kept as separate rows.} Table~\ref{tab:crossmatch} lists the
per-survey census and the pairwise overlaps. The pair frequencies span roughly
two orders of magnitude, from TESS$\times$LAMOST (\lf{924{,}001} stars) down to
\textit{Kepler}$\times$APOGEE (\lf{19{,}713}), which motivates the inverse-square-root
pair weighting used in the alignment objective
(Section~\ref{sec:training}). Notably, \textit{Kepler} and GALAH have
\emph{zero} common stars (northern vs.\ southern footprints): these two
modalities are never observed together and can only be related transitively,
through the shared latent space. \lf{Counting the encoded
non-\textit{Gaia} surveys per star, 1{,}207{,}540 stars have exactly two,
137{,}813 have three, and 16{,}263 have four; no star is covered by all five.
Counting \emph{Gaia}~XP as well, 4{,}658 stars have a single encoded modality;
they enter alignment training as single-modality stars
(Section~\ref{sec:training}).}

\begin{table}
\centering
\caption{Survey census and pairwise overlaps in the \lf{cross-match} (unique
stars \lf{with at least two encoded modalities, 1{,}381{,}527 in total; \textit{Gaia}~XP counts as a modality but is not listed}). The diagonal gives each survey's total; off-diagonal
entries give the number of stars observed by both surveys.}
\label{tab:crossmatch}
\begin{tabular}{lrrrrr}
\toprule
 & \textit{Kepler} & TESS & LAMOST & APOGEE & GALAH \\
\midrule
\textit{Kepler} & \lf{90{,}394} & \lf{68{,}807} & \lf{65{,}936} & \lf{19{,}713} & \lf{0} \\
TESS   &  & \lf{1{,}231{,}229} & \lf{924{,}001} & \lf{213{,}691} & \lf{184{,}568} \\
LAMOST &  &  & \lf{1{,}051{,}825} & \lf{129{,}985} & \lf{59{,}529} \\
APOGEE &  &  &  & \lf{297{,}005} & \lf{52{,}327} \\
GALAH  &  &  &  &  & \lf{243{,}029} \\
\bottomrule
\end{tabular}
\end{table}

\begin{table}[t]
\centering
\small
\setlength{\tabcolsep}{4pt}
\begin{tabular}{llrlrl}
\toprule
Modality & Architecture & Params & Input Length & $d_i$ & Pre-training labels \\
\midrule
\emph{Gaia} XP & Spectral ViT & 38.5\,M & $340$ & 512 & $T_{\mathrm{eff}}$\textsuperscript{a} \\
LAMOST & Spectral ViT & 615.3\,M & $4096$ & 2048 & $T_{\mathrm{eff}}$, $\log g$, [Fe/H] \\
APOGEE & Spectral ViT & 154.2\,M & $8576$ & 1024 & $T_{\mathrm{eff}}$, $\log g$, [Fe/H] \\
GALAH & Spectral ViT & 154.4\,M & $14{,}420$ & 1024 & $T_{\mathrm{eff}}$, $\log g$, [Fe/H] + $11$ elements, $v\sin i$ \\
\emph{Kepler} & \lf{GenZ} & \lf{19.1\,M\textsuperscript{d}} & \lf{$6\times4409$} & \lf{192} & $P_{\mathrm{rot}}$, $\log g$, $M_K$ \\
TESS & \lf{GenZ}\textsuperscript{c} & \lf{19.2\,M\textsuperscript{d}} & $4\times1000$ & \lf{192} & $P_{\mathrm{rot}}$, $\log g$\textsuperscript{b}, $M_T$ \\
\bottomrule
\end{tabular}
\caption{The six frozen unimodal encoders. Input Length is the number of flux bins
(spectra) or channels and time samples (light curves). $d_i$ is the feature
dimensionality. All encoders combine a self-supervised objective with the listed
supervised heads; missing labels contribute zero gradient. Each encoder is
trained on its own survey with its own split, independent of the alignment
split (Section~\ref{sec:evaluation}).
\textsuperscript{a}\,GSP-Phot, back-filled through the cross-match from
LAMOST/APOGEE/GALAH where GSP-Phot is absent.
\textsuperscript{b}\,\emph{Gaia} \texttt{logg\_gspphot}, not spectroscopic.
\textsuperscript{c}\,A $100$-way sector classification additionally supervises the
instrument branch, which is discarded after pre-training.
\lf{\textsuperscript{d}\,$14.3$\,M joint-embedding encoder and a $4.8$\,M flow-matching forecaster used only during pre-training.}}
\label{tab:encoders}
\end{table}

\begin{table}[t]
\centering
\small
\setlength{\tabcolsep}{4pt}
\begin{tabular}{llcccccc}
\toprule
Model & Readout & $\log P_{\mathrm{rot}}$ & $T_{\mathrm{eff}}$ & $\log g$ & [Fe/H] & $M_K$ & Mean \\
\midrule
\multicolumn{8}{l}{\emph{Short budget ($8{,}000$ training stars, $10{,}000$ steps)}} \\
Generative alone & generator state & 0.899 & 0.441 & 0.661 & 0.024 & 0.162 & 0.437 \\
Joint embedding alone & $z$ & 0.935 & 0.535 & 0.792 & 0.039 & 0.210 & 0.502 \\
GenZ (generative + joint embedding) & $z$ & 0.928 & 0.532 & 0.784 & 0.041 & 0.213 & 0.500 \\
\midrule
\multicolumn{8}{l}{\emph{Matched budget ($400{,}000$ steps, width 304)}} \\
Joint embedding alone & $z$ & 0.816 & 0.527 & 0.817 & 0.038 & 0.216 & 0.483 \\
GenZ (generative + joint embedding) & $z$ & 0.926 & 0.551 & 0.837 & 0.041 & 0.227 & 0.516 \\
\bottomrule
\end{tabular}
\caption{Ablation of the GenZ light-curve encoder on \textit{Kepler}, with
supervised heads. Ridge $R^2$ on frozen features of $8{,}000$ validation stars.
$M_K$ is the absolute magnitude; rotation period, $\log g$ and $M_K$ are
pre-training labels, $T_{\mathrm{eff}}$ and [Fe/H] are not. A
generator alone is the weakest option, and at a matched budget adding the
generator to the joint-embedding encoder raises the mean by $0.033$, mostly
through rotation period. The two blocks use different budgets and encoder
variants and are not directly comparable. On TESS the two are within noise of
each other.}
\label{tab:genz}
\end{table}

\subsection{Labels}\label{app:labels}
Age labels are drawn from a tiered merge of twelve catalogues, combined into a single
consensus age by a fixed priority order that reflects each method's reliability:
asteroseismology \citep[APOKASC-3,][]{Pinsonneault2025_apokasc3} first, then cluster ages
\citep{HuntReffert2024, Van-Lane_2025_chronoflow}, then field gyrochronology
\citep{Bouma2024, Lu2024_gyro}, then isochrone and spectroscopic ages, drawn from StarHorse
\citep{Anders2022_starhorse}, GALAH~DR4 \citep{galah:dr4} and the LAMOST subgiant
sample of \citet{XiangRix2022}, and the young moving-group sample of
\citet{Kounkel2022UntanglingTG}.
Three further catalogues apply the \emph{gyrointerp} framework
\citep{Bouma2023_gyrointerp} to rotation periods from \emph{Kepler}
\citep{Kamai2026_TheMaunder} and TESS \citep{Boyle2026_tars}.
Where a star is dated by several catalogues the highest-priority method wins, and its
origin is recorded per star. Of $683{,}951$ dated stars we keep $518{,}638$:
asteroseismic and cluster ages regardless of quoted error; ages with relative error
below $0.4$; and ages from catalogues without errors only when at least two other
catalogues agree within $30\%$ of their median.\\
Rotation-based tiers (about $13\%$ of age-labelled probe stars) derive from rotation
periods that FAME's light-curve encoders were trained on. Restricting the age label to
the other tiers preserves the margins over DESA ($0.58$ vs.\ $0.28$) and
\citet{Leung2024} ($0.87$ vs.\ $0.82$).

\subsection{Training}\label{sec:training}
Pre-training was done on a mixture of H100 and B200 GPUs. Each encoder was trained
until convergence with early stopping; training times vary between several hundred and
several thousand GPU-hours. \lf{The alignment module trains in about $7$ hours on one GPU.}\\
\textbf{Data.} \lf{Every survey and the alignment module share one split by sky position: a star's side is set by the
HEALPix pixel (nside $64$) of its own catalogue coordinates, with $15\%$ of the pixels held out for testing and $5\%$ for
validation, and test stars within $60''$ of another side are discarded. The alignment module is trained on all
$1{,}097{,}790$ cross-matched stars on the training side, with $75{,}666$ for validation. Single-modality stars
(\Cref{sec:data:crossmatch}) are sampled at their natural share; multimodal stars are weighted
by their rarest modality pair.}\\
\textbf{Objective.} \lf{The prediction term sums, over every ordered pair of modalities present for a star, the squared
error between the predicted and the target shared token, each pair weighted by the
inverse square root of its frequency. There is one predictor per target modality (hidden width $512$); the target
encoder is a moving average of the online one (momentum $0.996$ rising to $1$) and its tokens are standardized over the
batch. \emph{Gaia} astrometry is a view like the others, and its pairs take the smallest pair weight.}
Single-modality stars contribute to $\mathcal{L}_{\mathrm{res}}$,
$\mathcal{L}_{\mathrm{recon}}$ and $\mathcal{L}_{\mathrm{smooth}}$ only. The
variance and covariance moments are weighted by $1/q_a$, clipped at $20$ and
renormalized. $\mathcal{L}_{\mathrm{recon}}$ is the squared error on the masked
dimensions of the clean $z_i$ ($60\%$ masked, single pass). \lf{The prediction and variance
terms} have weight $25$, all others $1$. For $\mathcal{L}_{\mathrm{smooth}}$,
\lf{$\varepsilon=0.0131$} in coordinates normalized over $T_{\mathrm{eff}}\in[3000,7500]$\,K
and $\log g\in[0,5]$, giving $\sim$10 neighbours per batch.\\
\textbf{Architecture and optimization.} The Perceiver-IO uses \lf{$16$ latents of width $64$}
and one learned output query per modality, projected to $d_s=64$. We use AdamW
(learning rate $10^{-4}$, weight decay $10^{-4}$, $1{,}000$ warm-up steps, cosine
decay), batch size $256$, \lf{stop when the validation loss has not improved for $30$ epochs,} and keep the checkpoint with the lowest validation loss.

\subsection{Evaluation protocol}\label{sec:evaluation}
\paragraph{Exposure.} \lf{All test stars lie in the held-out sky regions of the split (\Cref{sec:training}), which
no encoder and no alignment module has seen, so neither their observations nor their labels entered any stage of
training.} Age and activity enter no encoder or alignment objective.

\paragraph{Probes.} All probes are ridge regressions on frozen, standardized
features, with the regularization chosen by leave-one-out error on the training
stars. \rev{\lf{\Cref{fig:probe_full} reports}, per arm, the mean over \lf{three training seeds} of the
per-seed median over 30 draws (3 probe seeds $\times$ 10 training subsamples),
with bars the seed s.d.; $n_{\mathrm{test}}$ is between \lf{8,282} ($v\sin i$) and
\lf{49,339} ($T_{\mathrm{eff}}$, $\log g$), and the supervised curve uses 3
training runs.} \Cref{tab:aion,tab:leungbovy} use \lf{3 probe seeds $\times$ 5} training
subsamples on a fixed test fold at the largest budget available per label
($2$k--$20$k); \Cref{tab:desa} uses $50$ subsamples with
$n_{\rm train}=500$ and $n_{\rm test}=307$ ($195$ for age), and reports medians
because a few DESA draws fail catastrophically. Error bars and spreads measure
readout noise, the variation from resampling which stars the probe is fit on;
they do not include encoder training noise, for which we have
single runs\lf{; alignment training noise is the seed spread shown in \Cref{fig:probe_full}}. Absent modalities enter the probe as zero blocks.

\paragraph{Fine-tuned models.} \lf{\Cref{tab:supervised_mdrop,tab:crossmodal} and the generation examples of
\Cref{sec:generation} are scored on the same held-out test stars.}

\paragraph{External models.} AION-1 embeddings are mean-pooled within each survey
block and concatenated; its \emph{Gaia} block also ingests parallax, position
and fluxes, whereas FAME-gaia reads only the sampled XP spectrum and the
astrometry channel. The model of \citet{Leung2024} is given \lf{its native non-label inputs (\Cref{tab:leungbovy})}, never label tokens, and is probed on its concatenated output
tokens. For DESA, rows
require at least $300$ stars outside its training set.

\paragraph{Rare populations.} Each member is matched to its $5$ nearest
neighbours in standardized $(T_{\mathrm{eff}},\log g,\mathrm{[Fe/H]},M_G,\varpi)$
among stars with the same modality signature and at least two modalities.
Per-modality tokens are mean-pooled over present modalities. Each feature block
is reduced to $64$ principal components and standardized within the training
folds, and classified with class-balanced logistic regression under $5$-fold
stratified cross-validation.

\subsection{Why a continuity penalty produces a Fourier geometry}
\label{app:fourier}
We sketch why minimising the smoothness penalty organises the shared
coordinates into sinusoidal modes. The argument motivates the observed
geometry rather than proving a theorem about the full objective.

\paragraph{The unnormalised penalty carries the density squared.}
We let $s(c)$ be the shared embedding at parameter $c$. An unnormalised graph
penalty $\tfrac{1}{n^2}\sum_{a\neq b} w_{ab}\lVert s_a-s_b\rVert^2$ is a sum
over pairs of stars drawn i.i.d.\ from the sampling density $p$, so its
expectation integrates against $p(x)p(y)$. Expanding at small bandwidth,
\begin{equation}
\frac{1}{n^2}\sum_{a\neq b} w_{ab}\lVert s_a-s_b\rVert^2
\;\longrightarrow\;
\varepsilon^{2}\!\int \lVert s'(c)\rVert^2\, p(c)^{2}\, dc ,
\end{equation}
one factor of $p$ per summation index. More generally, dividing the kernel by
$q_a^{\alpha}q_b^{\alpha}$ (with $q_a\!\propto\!p(c_a)$ a density estimate; the
kernel degree in \citet{Coifman2006_diffusionmaps}, a precomputed kernel density
estimate here) gives a continuum limit weighted by $p^{\,2-2\alpha}$.
Taking $\alpha=1$, i.e.\ $\tilde{w}_{ab}=w_{ab}/(q_aq_b)$, cancels the density
to leading order and leaves the unweighted Dirichlet energy
$E[s]=\int\lVert s'(c)\rVert^2\,dc$. Its Euler--Lagrange operator, under
Neumann boundary conditions, is the ordinary Laplacian $-d^2/dc^2$.

\paragraph{The scale constraint carries the density too.}
The energy alone is minimised by a constant; \lf{the} variance and covariance terms fix the scale, but as batch averages they impose unit variance under the sampling density $p$. Minimising the energy under that constraint is a Rayleigh--Ritz problem whose eigenfunctions satisfy $-s'' = \lambda\,p\,s$ and are warped by $p$. Weighting each variance and covariance moment by $1/q_a \propto 1/p(c_a)$, the $\alpha=1$ correction a second time, replaces the constraint by unit variance under Lebesgue measure; treating the hinge and covariance terms as equality constraints, the problem becomes
\begin{equation}
-s_n'' = \lambda_n\, s_n ,
\end{equation}
with no density anywhere.
The invariance term is left unweighted:
it compares two modalities of the same star, a per-pair quantity with no
density to cancel.

\paragraph{Fourier modes and their robustness.}
On $[0,L]$ with Neumann boundaries the eigenfunctions are
$s_n(c)=\cos(n\pi c/L)$, $\lambda_n=(n\pi/L)^2$: the observed ladder of
increasingly oscillatory coordinates. Even where the correction is imperfect,
the operator remains of Sturm--Liouville type, whose $n$-th eigenfunction has
exactly $n$ nodes, so the node ladder is preserved regardless of residual
density weighting. This robustness is why the ladder survives approximate
stationarity.

\paragraph{Why two coordinates degrade.}
The one-dimensional argument does not extend directly to two dimensions. The
distribution in $(T_{\mathrm{eff}},\log g)$ is neither translation invariant
nor defined on a rectangular domain, so higher eigenfunctions distort and mix
through near-degenerate eigenvalues.

\paragraph{Measuring stationarity.} \lf{We take the held-out test stars on the main sequence ($\log g > 4.2$,
$|\mathrm{[Fe/H]}| < 0.2$, 4200--6800 K; 34,522 stars), pool the shared token over the modalities each star has,
bin the stars into 32 equal-width $T_{\mathrm{eff}}$ bins, drop
bins with fewer than 50 stars (31 remain), average the shared embedding per bin,
centre, and form the Gram matrix $G$. The $\log g$ companion (\Cref{fig:symmetry_logg}) uses 32 bins over
$3.0 \le \log g < 4.7$ at $5000 \le T_{\mathrm{eff}} < 6000$ K and $|\mathrm{[Fe/H]}| < 0.2$ (34,025 stars).} Its best
Toeplitz approximation $T$ replaces each diagonal of $G$ by its mean, and
$R^2_{\mathrm{Toep}} = 1-\lVert G-T\rVert_F^2/\lVert G\rVert_F^2$; a
translation-invariant kernel gives $1$.
\lf{Survey coverage varies between stars, so the score also reflects the survey mix; the same stars are used for every model.}

\paragraph{Bandwidth.} $\varepsilon$ is fixed (chosen for ${\sim}10$ graph
neighbours per batch); edges are retained within a $3\varepsilon$ ball.
Optimising the bandwidth, including per-coordinate, is left to future work.

\subsection{Ablations}
\label{app:ablations}
\lf{The factorization and smoothness arms are compared at every label budget in \Cref{fig:probe_full}. \Cref{tab:ablations}
adds four arms that each change one further ingredient of FAME. In the first three, the smoothness graph is built on shuffled
$(T_{\mathrm{eff}},\log g)$ coordinates; the graph is replaced by a regression head on the same coordinates (weight $25$);
and the residual's supervised heads ($\mathcal{L}_{\mathrm{res}}$) are removed. Once the latent is factorized, none of
these moves the frozen probe by more than about $0.01$ on any label at either budget, and the Fourier geometry of the
shared stream is kept in all three. The fourth arm adds an orthogonality penalty between the two streams: the linear
centered kernel alignment \citep{Kornblith2019_cka} between the shared and the residual token of each modality, with weight $10$. The penalty works
as intended (a ridge map from the shared token explains at most $0.06$ of the residual's variance, against $0.72$ to
$0.97$ in FAME) and it leaves the shared stream's geometry in place, but it degrades the downstream probe on every label.
The loss is largest at $500$ labels, where the probe fails on activity and $v\sin i$, and it remains at $20{,}000$
labels, most clearly on activity and $v\sin i$. This is the expected outcome: stellar information is not exclusively
shared or exclusively private, so forcing the streams apart removes from the residual what it has in common with the
shared stream and distorts what is left.}

\begin{table}[h]
\centering
\caption{\lf{Ablations of the alignment module, one changed ingredient per row: frozen ridge probe $R^2$ on the full
latent at $500$ and at $20{,}000$ training labels (median over probe seeds and label draws; protocol in
\Cref{sec:evaluation}), and the Toeplitz fraction $R^2_{\mathrm{Toep}}$ of the shared stream's Gram matrix in
$T_{\mathrm{eff}}$ (\Cref{sec:smoothness}). FAME is the mean of three training seeds (s.d.\ at most $0.005$); every
other row is one run. ``$<0$'' marks a probe that is worse than predicting the mean.}}
\label{tab:ablations}
\small
\begin{tabular}{l cccccc c}
\toprule
arm & $T_{\mathrm{eff}}$ & $\log g$ & [Fe/H] & age & activity & $v\sin i$ & $R^2_{\mathrm{Toep}}$ \\
\midrule
\multicolumn{8}{l}{\lf{\emph{$500$ labels}}} \\
\lf{FAME} & \lf{0.891} & \lf{0.912} & \lf{0.794} & \lf{0.649} & \lf{0.397} & \lf{0.658} & \lf{0.95} \\
\lf{graph on shuffled $(T_{\mathrm{eff}},\log g)$} & \lf{0.891} & \lf{0.910} & \lf{0.794} & \lf{0.656} & \lf{0.394} & \lf{0.664} & \lf{0.93} \\
\lf{regression head on $(T_{\mathrm{eff}},\log g)$} & \lf{0.890} & \lf{0.910} & \lf{0.790} & \lf{0.651} & \lf{0.385} & \lf{0.656} & \lf{0.97} \\
\lf{FAME without $\mathcal{L}_{\mathrm{res}}$} & \lf{0.888} & \lf{0.911} & \lf{0.784} & \lf{0.651} & \lf{0.396} & \lf{0.659} & \lf{0.95} \\
\lf{FAME with orthogonality penalty} & \lf{0.608} & \lf{0.745} & \lf{0.470} & \lf{0.161} & \lf{$<0$} & \lf{$<0$} & \lf{0.94} \\
\midrule
\multicolumn{8}{l}{\lf{\emph{$20{,}000$ labels}}} \\
\lf{FAME} & \lf{0.943} & \lf{0.959} & \lf{0.884} & \lf{0.774} & \lf{0.639} & \lf{0.811} & \\
\lf{graph on shuffled $(T_{\mathrm{eff}},\log g)$} & \lf{0.942} & \lf{0.958} & \lf{0.884} & \lf{0.776} & \lf{0.641} & \lf{0.810} & \\
\lf{regression head on $(T_{\mathrm{eff}},\log g)$} & \lf{0.944} & \lf{0.960} & \lf{0.883} & \lf{0.775} & \lf{0.644} & \lf{0.810} & \\
\lf{FAME without $\mathcal{L}_{\mathrm{res}}$} & \lf{0.941} & \lf{0.959} & \lf{0.882} & \lf{0.776} & \lf{0.648} & \lf{0.807} & \\
\lf{FAME with orthogonality penalty} & \lf{0.940} & \lf{0.955} & \lf{0.872} & \lf{0.763} & \lf{0.535} & \lf{0.774} & \\
\bottomrule
\end{tabular}
\end{table}

\FloatBarrier
\subsection{rare-population probes}
\label{app:anomaly_ci}
\begin{table}[!ht]
\centering
\footnotesize
\caption{\rev{Rare populations in the residual stream: \rev{linear-probe AUC against matched controls} \lf{on test stars from the held-out sky regions, mean over three training seeds}.}}
\begin{tabular}{lrccc}
\toprule
Population & $n$ & shared & residual & $z_i$ \\
\midrule
\lf{s-process (Ba/Sr)}        & \lf{61} & \lf{0.42} & \lf{0.57} & \lf{\textbf{0.65}} \\
\lf{GCAS ($\gamma$\,Cas/Be)}  & \lf{20} & \lf{0.58} & \lf{\textbf{0.59}} & \lf{\textbf{0.59}} \\
\lf{DSCT ($\delta$\,Scuti)}   & \lf{20} & \lf{0.58} & \lf{\textbf{0.62}} & \lf{\textbf{0.62}} \\
\lf{ECL (eclipsing)}          & \lf{79} & \lf{0.87} & \lf{0.92} & \lf{\textbf{0.94}} \\
\lf{Li-rich giants}           & \lf{57} & \lf{0.75} & \lf{\textbf{0.80}} & \lf{\textbf{0.80}} \\
\bottomrule
\end{tabular}
\label{tab:anomaly}
\end{table}
\lf{Table~\ref{tab:anomaly} reports seed means. Table~\ref{tab:anomaly_ci} adds the spread over the three training seeds
of FAME and, for each seed, a bootstrap 95\% interval over test stars (same folds) for the paired residual $-$ shared
difference. The probe is a class-balanced logistic regression ($C=1$, five-fold) on 64 principal components of each
feature block, fitted on the training folds; shared and residual vectors are means over present modalities and $z_i$ is
the concatenation of the frozen encoder features ($4{,}992$-d), which does not depend on the seed. The difference is
positive on average for all five populations. Its interval excludes zero in two of three seeds for s-process stars and
eclipsing binaries, in one for Li-rich giants, and in none for GCAS and DSCT, which have $20$ members each among the
held-out stars.}

\begin{table}[h]
\centering
\caption{\lf{Seed spread and bootstrap intervals for Table~\ref{tab:anomaly}: AUC, mean $\pm$ s.d.\ over three training
seeds. $n$: population members / matched controls. Last column: seeds whose bootstrap 95\% interval of residual $-$
shared lies above zero.}}
\label{tab:anomaly_ci}
\small
\setlength{\tabcolsep}{4pt}
\begin{tabular}{lrccccc}
\toprule
Population & $n$ & shared & residual & $z_i$ & residual $-$ shared & seeds $>0$ \\
\midrule
\lf{s-process (Ba/Sr)}       & \lf{61 / 305} & \lf{$0.42\pm0.08$} & \lf{$0.57\pm0.06$} & \lf{0.65} & \lf{$+0.15\pm0.13$} & \lf{2 of 3} \\
\lf{GCAS ($\gamma$\,Cas/Be)} & \lf{20 / 82}  & \lf{$0.58\pm0.06$} & \lf{$0.59\pm0.11$} & \lf{0.59} & \lf{$+0.01\pm0.17$} & \lf{0 of 3} \\
\lf{DSCT ($\delta$\,Scuti)}  & \lf{20 / 75}  & \lf{$0.58\pm0.03$} & \lf{$0.62\pm0.03$} & \lf{0.62} & \lf{$+0.03\pm0.05$} & \lf{0 of 3} \\
\lf{ECL (eclipsing)}         & \lf{79 / 386} & \lf{$0.87\pm0.03$} & \lf{$0.92\pm0.02$} & \lf{0.94} & \lf{$+0.05\pm0.03$} & \lf{2 of 3} \\
\lf{Li-rich giants}          & \lf{57 / 247} & \lf{$0.75\pm0.02$} & \lf{$0.80\pm0.02$} & \lf{0.80} & \lf{$+0.05\pm0.04$} & \lf{1 of 3} \\
\bottomrule
\end{tabular}
\end{table}

\subsection{Encoder scaling}
\label{app:scaling}

\begin{figure}[!ht]
\centering
\includegraphics[width=0.95\textwidth]{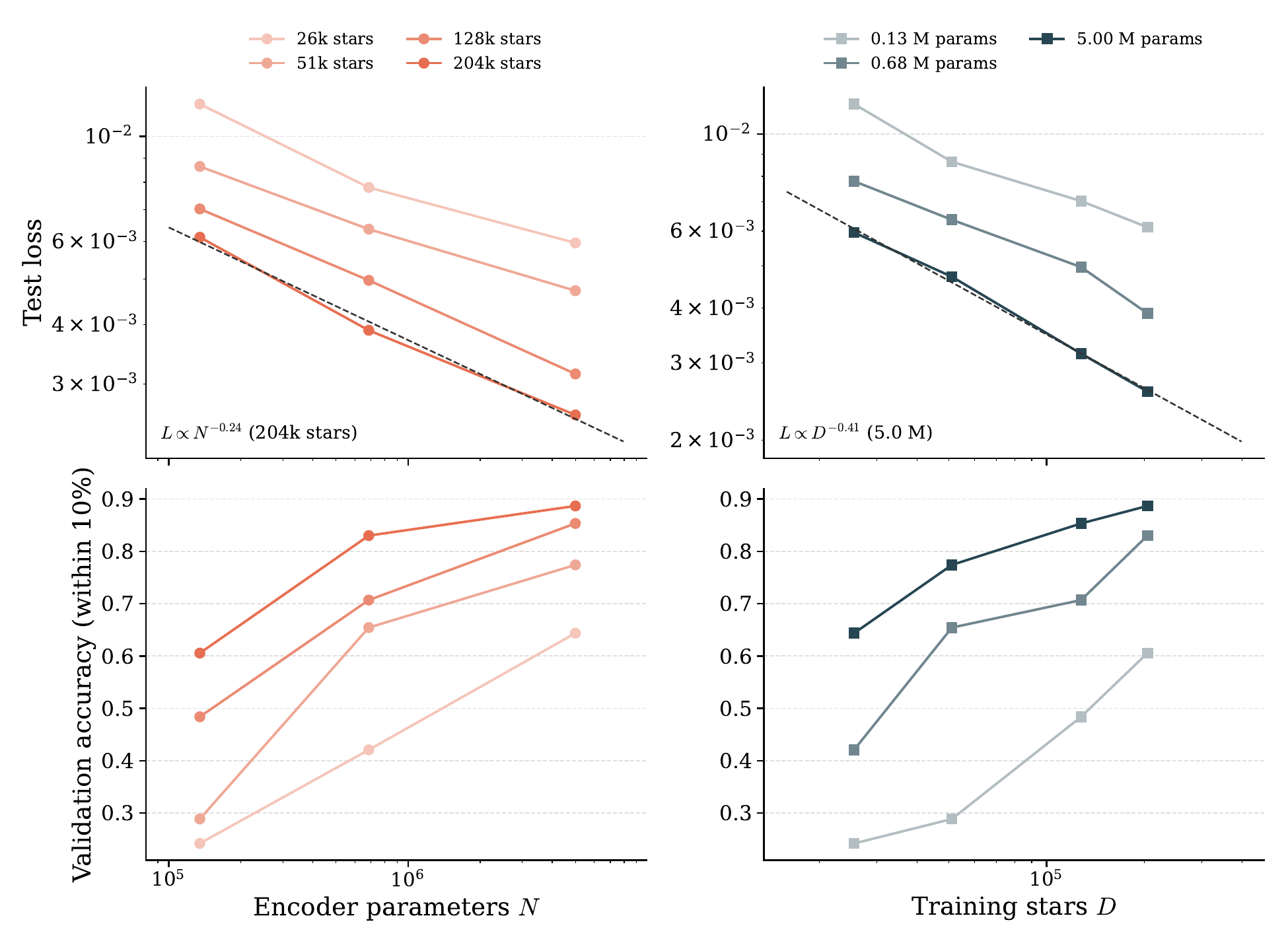}
\caption{\rev{Pretraining test loss of the APOGEE spectra encoder against model
size (left, one curve per training-set size) and training-set size (right, one
curve per model size); log--log axes. Dashed: power-law fits to the
$204$k-spectra and $5$\,M-parameter series. One run per cell, at most 10
epochs, each scored on the held-out $10\%$ of its own random draw.}
\lf{Bottom row: fraction of validation predictions within $10\%$ of the label
($T_{\rm eff}$, $\log g$, [Fe/H]; normalised units) after the last epoch.}}
\label{fig:scaling_spectra}
\end{figure}

\begin{figure}[!ht]
\centering
\includegraphics[width=0.95\linewidth]{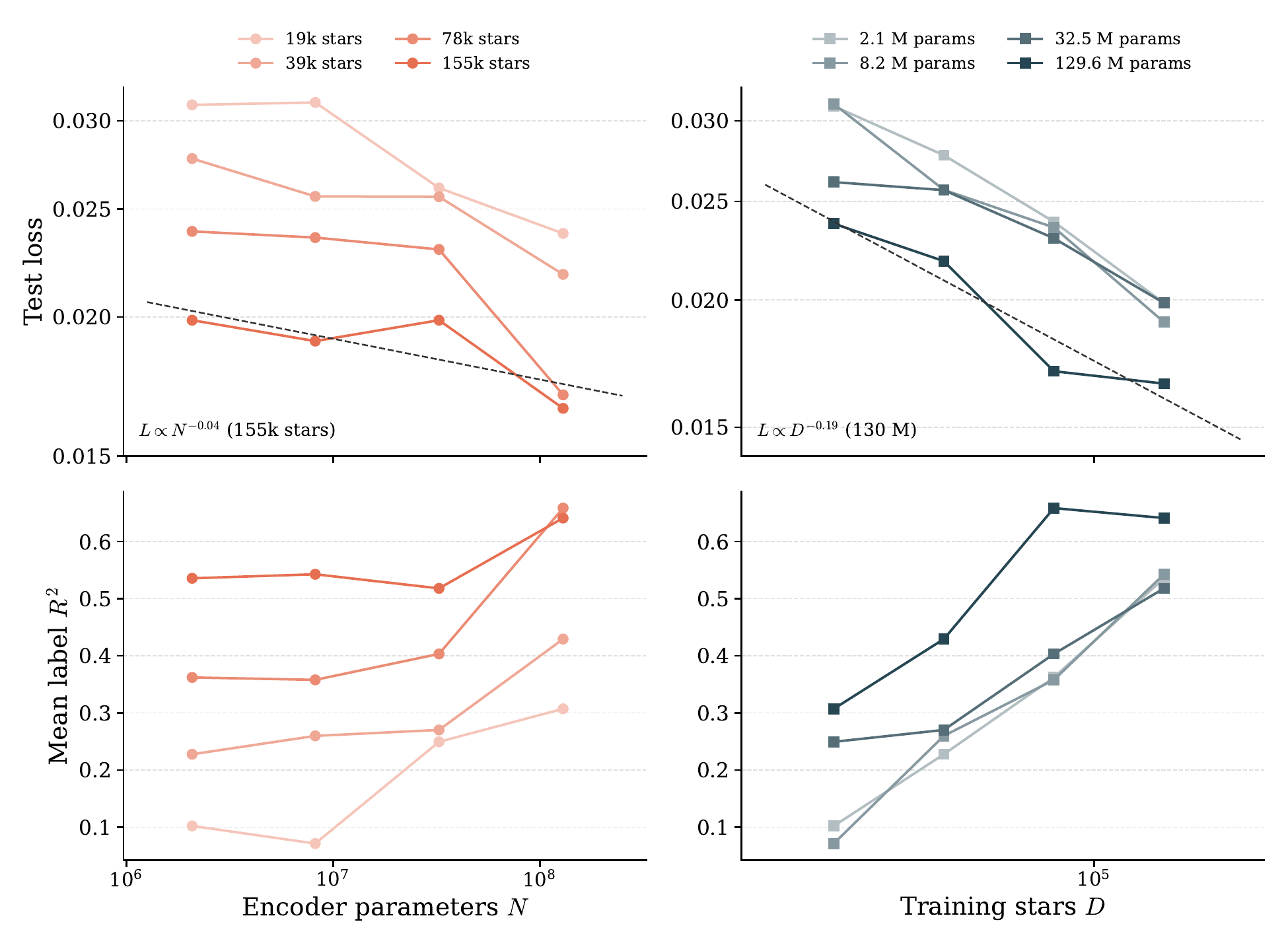}
\caption{\rev{Pretraining test loss of the Kepler light-curve encoder (mean
pinball over rotation period, $\log g$ and absolute magnitude) against model size
(left, one curve per training-set size) and training-set size (right, one curve
per width); log--log axes. Dashed: power-law fits to the $155$k-star and
$129.6$\,M series. One run per experiment, 20 epochs, all scored on one fixed test
split of $19{,}200$ stars. The $129.6$\,M width ran with a smaller batch and four
times the optimizer steps of the others.}
\lf{Bottom row: mean $R^2$ over the three targets on the same test split.}}
\label{fig:scaling_kepler}
\end{figure}

\begin{figure}[!ht]
\centering
\includegraphics[width=0.95\linewidth]{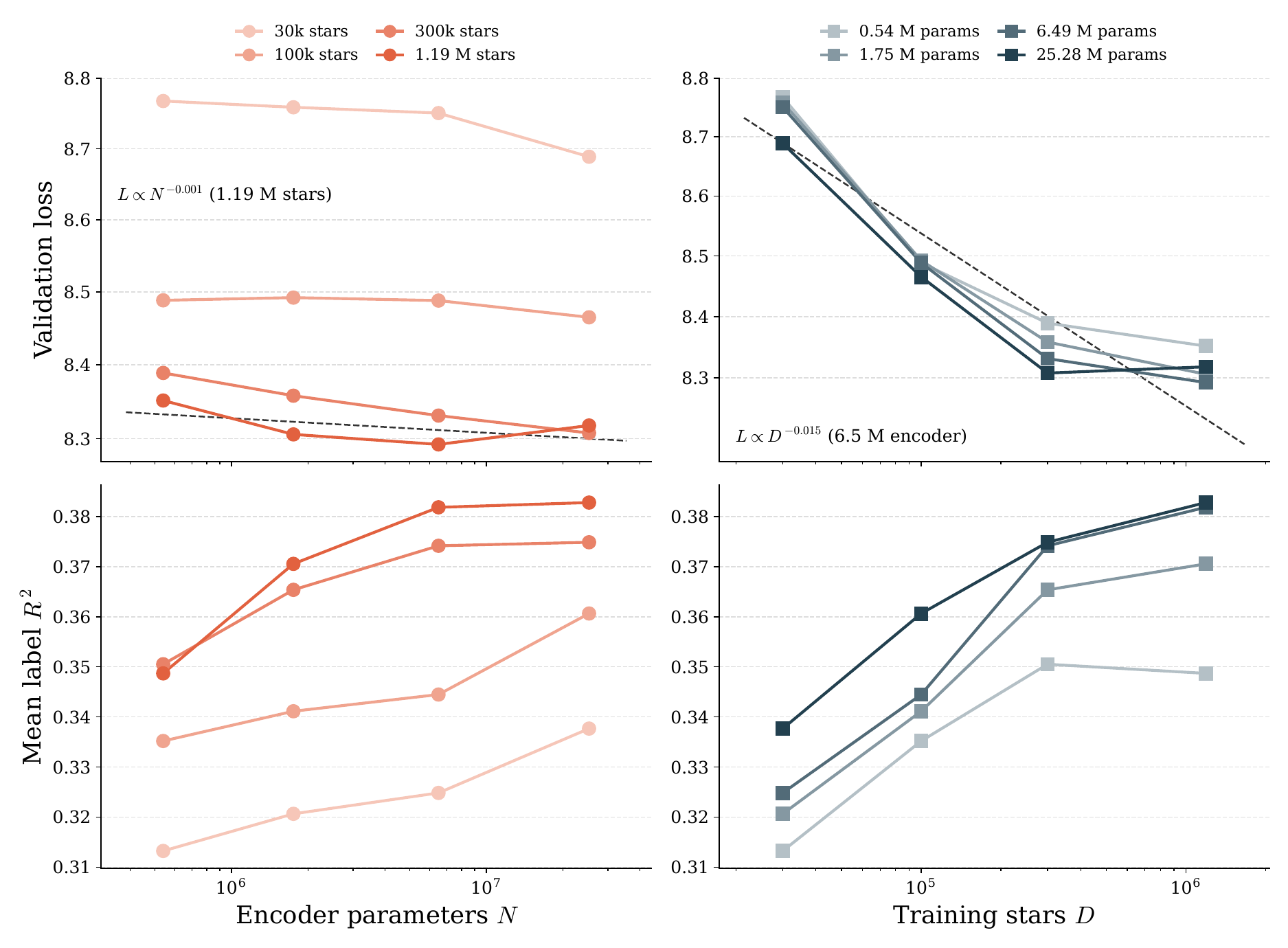}
\caption{\lf{Validation loss (top) and mean label $R^2$ (bottom) of the TESS
light-curve encoder against model size (left, one curve per training-set size)
and training-set size (right, one curve per model size). Dashed: power-law fits
to the $1.19$\,M-star and $6.5$\,M-parameter series. One run per cell, trained with early stopping
(at most $400$k steps) and scored at its lowest validation loss on a fixed set of $38{,}839$ validation stars.
$R^2$ is the mean of cross-validated ridge probes for rotation period, $T_{\rm eff}$, $\log g$, [M/H] and absolute
magnitude on $8{,}000$ of these stars.}}
\label{fig:scaling_tess}
\end{figure}

\rev{To check that the encoders behave as expected under scaling, we ran
\lf{small-scale scaling experiments on one spectral encoder, APOGEE, on the
\emph{Gaia} XP encoder (data only), and on both light-curve encoders, Kepler and TESS; the three spectral encoders share
one architecture, so APOGEE stands for the family. Each experiment measures the
pretraining loss, one run per cell, together with a score on the encoder's own
label targets (bottom rows of
\Cref{fig:scaling_spectra,fig:scaling_kepler,fig:scaling_tess}); none measures
downstream performance of the aligned model.} The APOGEE and Kepler experiments
used a different training set from the encoders in FAME.}

\begin{figure}[!ht]
\centering
\includegraphics[width=0.5\textwidth]{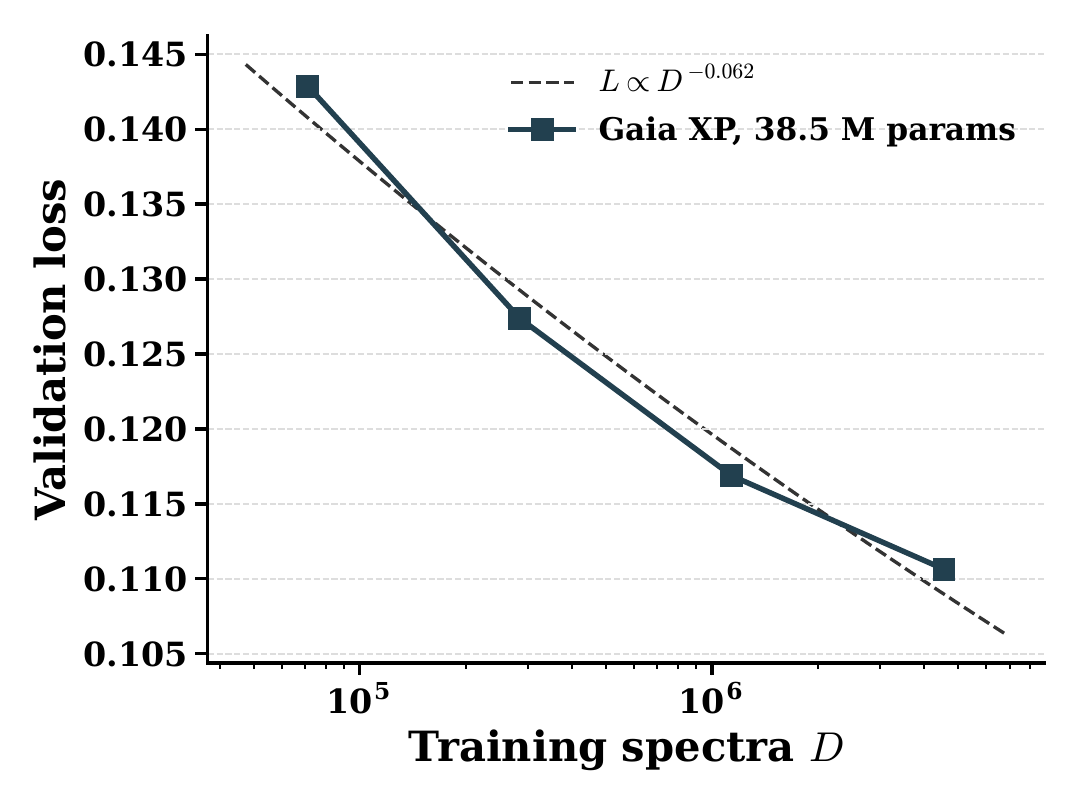}
\caption{\lf{Validation loss of the \emph{Gaia} XP architecture ($38.5$\,M parameters) against training-set size, on the same split; log--log axes. The loss is the pretraining objective (masked reconstruction plus $T_{\mathrm{eff}}$ regression, equal weights); each point is the lowest value of a run stopped after 40 epochs without improvement. The three subsets were trained in two legs (46 epochs, then continued from those weights with the optimizer reset and a constant learning rate); the full set in one run. The smallest subset overfits after its best epoch. Dashed: power-law fit.}}
\label{fig:scaling_gaia}
\end{figure}

\rev{\textbf{Spectra.} For APOGEE we trained three model sizes ($0.13$, $0.68$
and $5.0$\,M parameters) on four training-set sizes ($26$k to $204$k spectra)
with the pretraining objective of \Cref{sec:model}, each for at most 10 epochs,
and scored each run on the held-out $10\%$ of its own draw
(\Cref{fig:scaling_spectra}). The test loss follows power laws in both model
size and data, $L \propto N^{-0.24}$ at $204$k spectra and
$L \propto D^{-0.41}$ at $5$\,M parameters, with no saturation in the range
tested. \lf{The fraction of validation predictions within $10\%$ of the label
rises monotonically in both axes, from $0.24$ to $0.89$ across the grid.}
Power-law scaling has also been reported for other models of stellar spectra
\citep{Raski2025ScalingLF,Lu2026SpectraAL}. The encoder used in FAME
($154$\,M parameters, $534$k spectra, 137 epochs; \Cref{tab:encoders}) is
beyond this range and was sized by extrapolating these curves.}
\lf{\textbf{\emph{Gaia} XP.} We retrained the FAME \emph{Gaia} XP architecture ($38.5$\,M parameters) on the same split with four training-set sizes: seeded subsets of $71$k, $285$k and $1.14$\,M spectra, and the full $4.56$\,M. The validation loss falls from $0.143$ to $0.111$, roughly $L \propto D^{-0.062}$ (\Cref{fig:scaling_gaia}). No plateau is reached, but the returns shrink steadily: the local slope halves, from $-0.083$ to $-0.040$, across the range. This data scaling may explain why AION-gaia beats FAME-gaia on every target (\Cref{tab:aion}): AION-1 was pretrained on about $45$ million stars \citep{Parker2025_aion1}, about ten times our full training set.}

\rev{\textbf{Light curves.} For Kepler we trained four widths of the paper's
recipe ($2.1$, $8.2$, $32.5$ and $129.6$\,M parameters) on four training-set
sizes (seeded subsamples of $19$k, $39$k and $78$k stars, and the full $155$k
split), each from scratch for 20 epochs, and scored all 16 runs on one fixed
test split of $19{,}200$ stars with the mean pinball loss over the encoder's
supervised targets (rotation period, $\log g$, absolute magnitude;
\Cref{fig:scaling_kepler}). Every width improves monotonically with data, with
slopes between $D^{-0.13}$ and $D^{-0.23}$ ($D^{-0.19}$ at $129.6$\,M), about
half the spectral exponent. Scaling with model size is weak: over a $60\times$
range in parameters the slopes are $N^{-0.04}$ to $N^{-0.08}$, and at every
training-set size the largest width is $17$--$30\%$ below the smallest, with
most of the gain at the full width. That width was trained with a smaller batch
(16 against 64) and so four times the optimizer steps, so its gain reflects
width and training length together. Training length matters at this budget: the
full width at $78$k stars is within $2\%$ of its full-data run, and the released
$129.6$\,M encoder, trained to convergence on the full split, reaches $0.0150$
against $0.0166$ after 20 epochs. \citet{Pan2024TheSL} report power-law scaling
for an autoregressive model of Kepler light curves evaluated on $\log g$; our
objective and labels differ, and reconciling the two is beyond this study.
\lf{The mean $R^2$ over the three targets rises with data at every width, from
$0.1$--$0.3$ at $19$k stars to $0.52$--$0.64$ at $155$k.}}

\lf{\textbf{TESS.} For TESS we trained four encoder sizes ($0.54$, $1.75$,
$6.49$ and $25.28$\,M parameters) on four training-set sizes ($30$k, $100$k,
$300$k and $1.19$\,M stars; \Cref{fig:scaling_tess}). The validation loss falls
by about $5\%$ from the smallest to the largest training set and is nearly flat
in model size ($L \propto D^{-0.015}$ at $6.5$\,M parameters,
$L \propto N^{-0.001}$ at $1.19$\,M stars). The mean label $R^2$ rises with
both, from $0.31$ at the smallest cell to $0.38$ at the largest.}

\FloatBarrier
\subsection{Additional results}\label{app:results}

\begin{figure}[!ht]
    \centering
    \includegraphics[width=\linewidth]{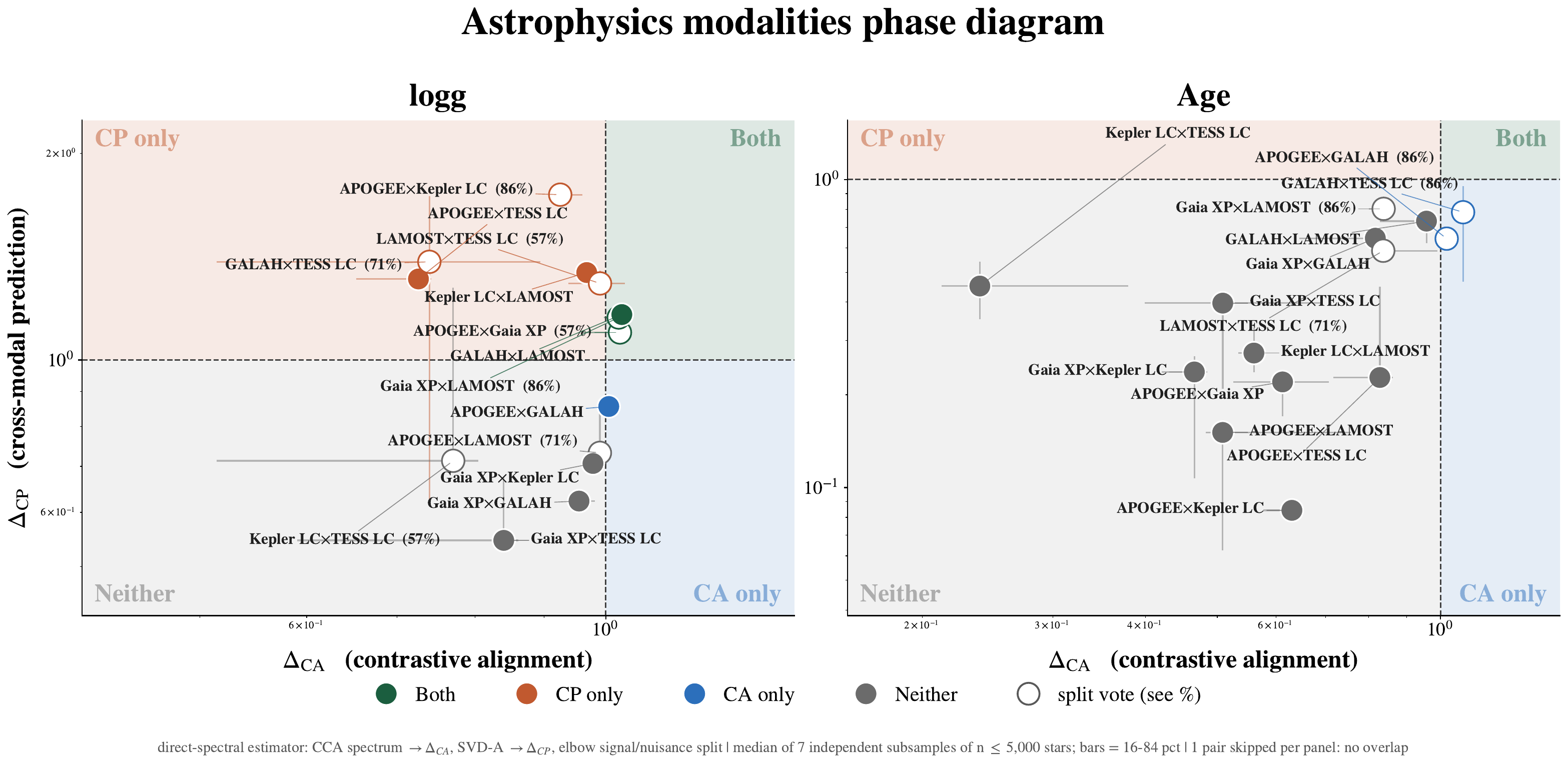}
    \caption{Phase diagram prediction for signal recovery based on \citet{kamai2026_align_vs_pred}. The left panel shows the prediction of $\log g$ and the right panel the predictions of stellar age. Each prediction used a small number of labeled samples ($5{,}000$), and the pre-trained features to predict recovery regimes for cross-prediction and cross-alignment methods. It can be seen that many pairs, mainly in the stellar age case, sit in the \emph{Neither} regime, where none of the methods are optimal.}
    \label{fig:phase_diagram}
\end{figure}

\paragraph{Cross-modal recovery.}
\rev{\lf{\Cref{tab:crossmodal} gives} the full cross-modal recovery
experiment of \Cref{sec:results_hidden}; and
\Cref{fig:phase_diagram} the regime prediction of \citet{kamai2026_align_vs_pred}
for the survey pairs.}

\begin{table}[t]
\centering
\caption{Cross-modal recovery of two survey-specific quantities
\lf{($n_{\mathrm{test}}=43{,}387$ activity / $33{,}130$ $v\sin i$, from the held-out sky regions; FAME rows are means of three fine-tuning seeds).} Unimodal arms are fit on a single
survey's frozen $z_i$; FAME arms are fine-tuned with dropout ($p=0.5$) on
the label-bearing survey (LAMOST for activity, APOGEE/GALAH for $v\sin i$),
and both FAME rows of a column are the same model. The last row, with that
survey withheld from every test star, is the cross-modal test.
Both targets are modelled in log space and MAE is in dex: $\log R'_{\mathrm{HK}}$
for activity, $\log_{10}(v\sin i/\mathrm{km\,s^{-1}})$ for $v\sin i$.}
\label{tab:crossmodal}
\begin{tabular}{lcccc}
\toprule
& \multicolumn{2}{c}{Activity ($\log R'_{\mathrm{HK}}$)} & \multicolumn{2}{c}{$\log_{10} v\sin i$} \\
\cmidrule(lr){2-3}\cmidrule(lr){4-5}
& $R^2$ & MAE & $R^2$ & MAE \\
\midrule
\multicolumn{5}{l}{\emph{Unimodal}}\\
\quad LAMOST       & \lf{0.661} & \lf{0.098} & \lf{0.419} & \lf{0.138} \\
\quad APOGEE       & \lf{0.165} & \lf{0.159} & \lf{0.672} & \lf{0.107} \\
\quad GALAH        & \lf{0.157} & \lf{0.160} & \lf{0.588} & \lf{0.098} \\
\quad \emph{Gaia} XP & \lf{0.367} & \lf{0.140} & \lf{0.547} & \lf{0.124} \\
\quad TESS LC      & \lf{0.385} & \lf{0.139} & \lf{0.470} & \lf{0.133} \\
\quad \emph{Kepler} LC & \lf{0.161} & \lf{0.159} & \lf{0.337} & \lf{0.148} \\
\quad Astrometry   & \lf{0.142} & \lf{0.161} & \lf{0.326} & \lf{0.149} \\
\midrule
\multicolumn{5}{l}{\emph{Multimodal}}\\
\quad XGBoost on $z_i$ (pre-alignment) & \lf{0.703} & \lf{0.092} & \lf{0.870} & \lf{0.066} \\
\quad \textbf{FAME (fine-tuned)} & \lf{\textbf{0.739}} & \lf{\textbf{0.087}} & \lf{\textbf{0.895}} & \lf{\textbf{0.060}} \\
\midrule
\multicolumn{5}{l}{\emph{Label survey withheld}}\\
\quad FAME, withheld & \lf{0.533} & \lf{0.121} & \lf{0.622} & \lf{0.115} \\
\bottomrule
\end{tabular}
\end{table}

\begin{figure}[!ht]
  \centering
  \includegraphics[width=\textwidth]{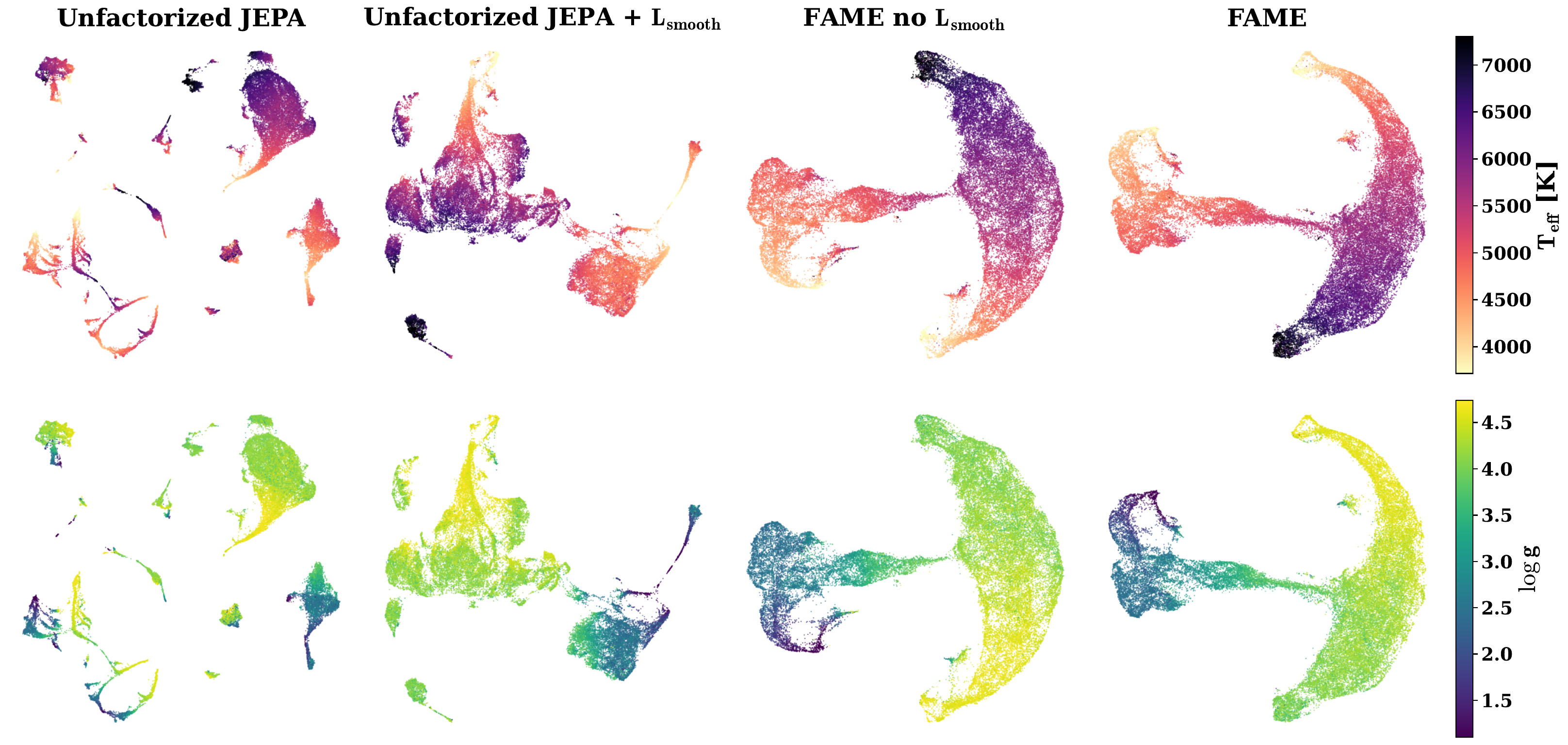}
  \caption{\lf{UMAP of the latent on test stars, coloured by $T_{\mathrm{eff}}$ (top) and $\log g$ (bottom). From left to right: the unfactorized model, the unfactorized model with $\mathcal{L}_{\rm{smooth}}$, FAME without $\mathcal{L}_{\rm{smooth}}$, and FAME (shared stream for the two factorized models). The two factorized models give one connected structure with smooth gradients in both labels, with or without $\mathcal{L}_{\rm{smooth}}$; the unfactorized latent is fragmented, and $\mathcal{L}_{\rm{smooth}}$ partly reconnects it.}}
  \label{fig:umap_smothness}
\end{figure}

\begin{figure}[!ht]
  \centering  \includegraphics[width=\linewidth]{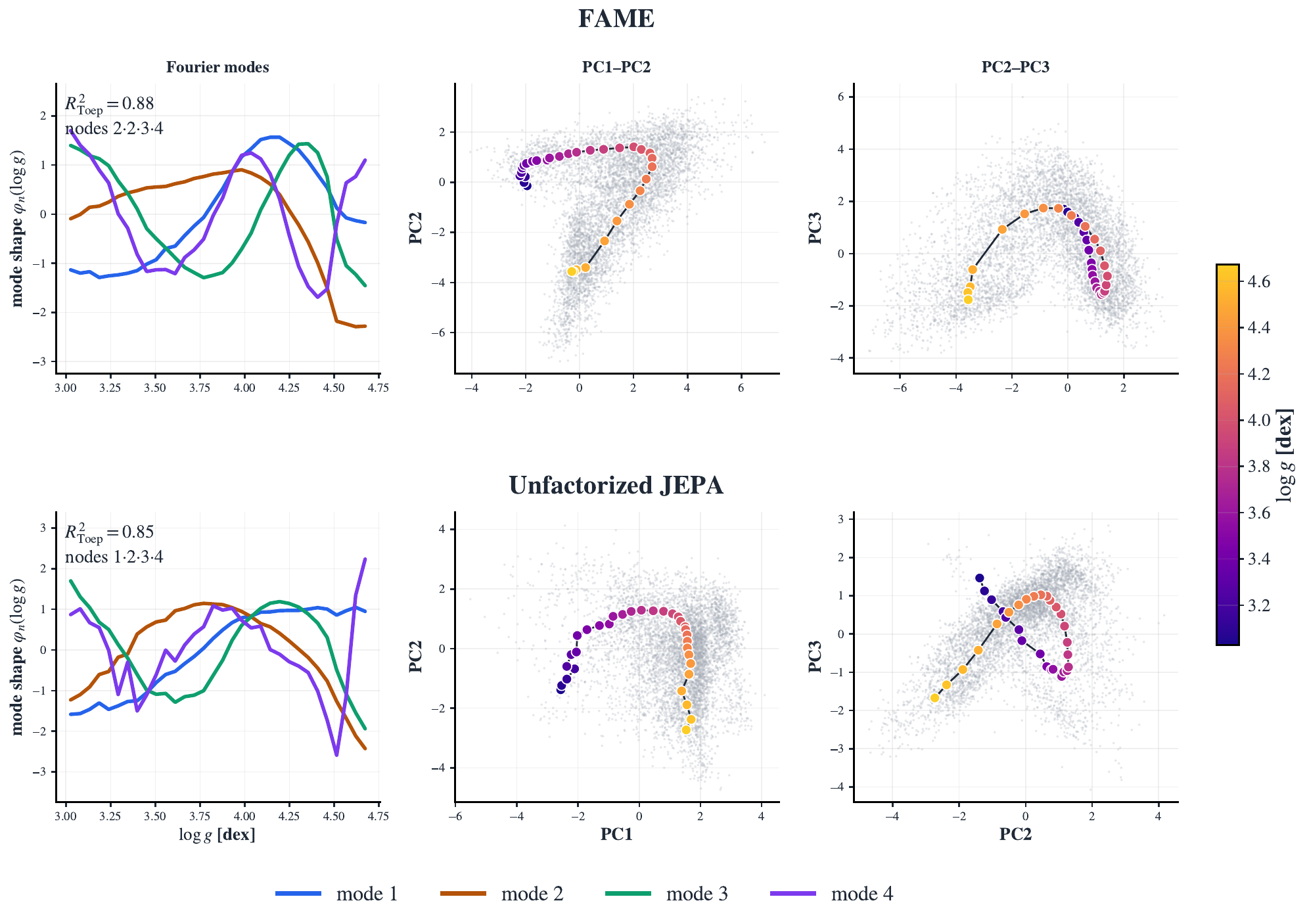}
  \caption{\lf{Same as \Cref{fig:symmetry}, but for $\log g$, for FAME (top) and the unfactorized model (bottom). The Fourier modes also appear in $\log g$; the two models are closer than in $T_{\mathrm{eff}}$ ($R^2_{\mathrm{Toep}}=0.88$ against $0.85$), and FAME's low modes are smoother.}}
  \label{fig:symmetry_logg}
\end{figure}

\paragraph{\lf{Geometry.}}
\lf{\Cref{fig:umap_smothness} shows the latent of FAME and of its three ablations; \Cref{fig:symmetry_logg} repeats the
Toeplitz test of \Cref{fig:symmetry} in $\log g$.}

\paragraph{Foundation-model comparisons.}
\rev{Supporting tables for \Cref{sec:foundation-comparison}: all three AION-1
sizes (\Cref{tab:aion_sizes}); \lf{catalogue labels as extra probe inputs}
(\Cref{tab:fair}); AION-1 encoded in one pass versus separate passes
(\Cref{tab:aion_separate}); SpecCLIP (\Cref{tab:specclip});
\citet{Leung2024} with its native inputs (\Cref{tab:leungbovy}); \lf{and an MLP probe against every model (\Cref{tab:mlp_all})}.}

\begin{table}[!ht]
\centering
\caption{All three AION-1 sizes (B/L/XL = base/large/xlarge) on the stars of
\Cref{tab:aion}; \lf{mean over 3 probe seeds and 5 training subsamples}. AION tokens are mean-pooled within each
survey block and concatenated. \emph{gaia}: \emph{Gaia}-only restriction;
AION's \emph{Gaia} block also ingests parallax, position and fluxes; FAME-gaia reads the sampled XP spectrum and the astrometry channel.}
\label{tab:aion_sizes}
\small
\begin{tabular}{lcccccccc}
\toprule
& & \multicolumn{3}{c}{AION} & & \multicolumn{3}{c}{AION-gaia} \\
\cmidrule(lr){3-5}\cmidrule(lr){7-9}
target & FAME & B & L & XL & FAME-gaia & B & L & XL \\
\midrule
\textbf{activity} & \lf{0.637} & \lf{0.302} & \lf{0.358} & \lf{0.253} & \lf{0.346} & \lf{0.436} & \lf{0.450} & \lf{0.418} \\
$\log P_{\rm rot}$ & \lf{0.804} & \lf{0.364} & \lf{0.402} & \lf{0.335} & \lf{0.310} & \lf{0.447} & \lf{0.456} & \lf{0.443} \\
$v\sin i$ & \lf{0.807} & \lf{0.541} & \lf{0.583} & \lf{0.510} & \lf{0.528} & \lf{0.646} & \lf{0.659} & \lf{0.649} \\
{[Fe/H]} & \lf{0.893} & \lf{0.780} & \lf{0.809} & \lf{0.727} & \lf{0.672} & \lf{0.846} & \lf{0.852} & \lf{0.841} \\
\textbf{age} & \lf{0.768} & \lf{0.626} & \lf{0.642} & \lf{0.602} & \lf{0.630} & \lf{0.686} & \lf{0.695} & \lf{0.686} \\
$T_{\rm eff}$ & \lf{0.960} & \lf{0.959} & \lf{0.965} & \lf{0.959} & \lf{0.923} & \lf{0.971} & \lf{0.971} & \lf{0.972} \\
$\log g$ & \lf{0.963} & \lf{0.946} & \lf{0.961} & \lf{0.954} & \lf{0.943} & \lf{0.967} & \lf{0.969} & \lf{0.967} \\
\bottomrule
\end{tabular}
\end{table}

\begin{table}[!ht]
\centering
\caption{\lf{Catalogue labels ($T_{\mathrm{eff}}$, $\log g$, [Fe/H]) as extra probe inputs for age and activity, given
to FAME and to AION-1 (large) restricted to \textit{Gaia}, on the stars and draws of \Cref{tab:aion}. The labels enter
the final ridge as one column holding an MLP prediction of the target from the three labels (labels only: that
prediction alone). Readouts of \Cref{tab:aion}: ridge on the concatenated tokens (FAME's width is $1{,}792$); an MLP
probe with two hidden layers, setting chosen per fit on a validation carve of the training subsample, with the labels
appended to its input; attention pooling, one learned query over the tokens, the same module for both models and
trained without the labels, then ridge. Bold: best per row.}}
\label{tab:fair}
\small
\begin{tabular}{llccccc}
\toprule
readout & target & labels only & AION-gaia & AION-gaia + labels & FAME & FAME + labels \\
\midrule
ridge & age & \lf{0.635} & \lf{0.695} & \lf{0.723} & \lf{0.769} & \lf{$\mathbf{0.782}$} \\
 & activity & \lf{0.209} & \lf{0.450} & \lf{0.469} & \lf{$\mathbf{0.637}$} & \lf{$\mathbf{0.637}$} \\
MLP & age & \lf{0.635} & \lf{0.720} & \lf{0.726} & \lf{0.815} & \lf{$\mathbf{0.816}$} \\
 & activity & \lf{0.209} & \lf{0.437} & \lf{0.441} & \lf{0.558} & \lf{$\mathbf{0.561}$} \\
attention & age & \lf{0.635} & \lf{0.712} & \lf{0.734} & \lf{0.777} & \lf{$\mathbf{0.787}$} \\
 & activity & \lf{0.209} & \lf{0.462} & \lf{0.479} & \lf{0.581} & \lf{$\mathbf{0.582}$} \\
\bottomrule
\end{tabular}
\end{table}

\begin{table}[!ht]
\centering
\caption{\rev{AION-1 (large) on the stars of \Cref{tab:aion}: all inputs in one pass (joint, the AION column of \Cref{tab:aion}); the \textit{Gaia} blocks from a \textit{Gaia}-only pass concatenated with the other blocks from a pass without \textit{Gaia} tokens (separate); and the \textit{Gaia}-only pass alone. Ridge on the block-pooled vector, \lf{mean over 3 probe seeds and 5 training subsamples}.}}
\label{tab:aion_separate}
\small
\begin{tabular}{lcccc}
\toprule
target & joint & separate & \textit{Gaia}-only & separate $-$ \textit{Gaia}-only \\
\midrule
activity & \lf{0.358} & \lf{0.444} & \lf{0.450} & \lf{$-0.006$} \\
$\log P_{\rm rot}$ & \lf{0.402} & \lf{0.447} & \lf{0.456} & \lf{$-0.009$} \\
$v\sin i$ & \lf{0.583} & \lf{0.648} & \lf{0.659} & \lf{$-0.011$} \\
{[Fe/H]} & \lf{0.809} & \lf{0.846} & \lf{0.852} & \lf{$-0.006$} \\
age & \lf{0.642} & \lf{0.685} & \lf{0.695} & \lf{$-0.010$} \\
$T_{\rm eff}$ & \lf{0.965} & \lf{0.970} & \lf{0.971} & \lf{$-0.001$} \\
$\log g$ & \lf{0.961} & \lf{0.967} & \lf{0.969} & \lf{$-0.002$} \\
\bottomrule
\end{tabular}
\end{table}

\begin{table}[!ht]
\centering
\caption{\lf{FAME vs.\ SpecCLIP \citep{Zhao2026_specCLIP} under a frozen ridge probe, on the test stars with a LAMOST spectrum. SpecCLIP is given LAMOST and \textit{Gaia} XP inputs; its three views are the two encoders alone and the two aligned models (CLIP and split). FAME is restricted to the same two surveys, or given all its surveys. Mean over 3 probe seeds and 5 training subsamples of $20$k stars ($5$k for $\log P_{\rm rot}$ and $v\sin i$). Activity is a LAMOST Ca\,\textsc{ii}\,H\,\&\,K measurement, so a LAMOST encoder re-measures it from the lines it came from. FAME-SSL: FAME pretrained without labels, all surveys (one training seed); it keeps the lead over SpecCLIP on rotation period and $v\sin i$ only. Bold: best per row.}}
\label{tab:specclip}
\small
\setlength{\tabcolsep}{4pt}
\begin{tabular}{lcccccc}
\toprule
 & \multicolumn{3}{c}{SpecCLIP} & & & \\
\cmidrule(lr){2-4}
target & encoder & CLIP & split & FAME, LAMOST + XP & FAME, all & FAME-SSL \\
\midrule
activity & \lf{0.582} & \lf{$\mathbf{0.656}$} & \lf{0.655} & \lf{0.613} & \lf{0.637} & \lf{0.575} \\
$\log P_{\rm rot}$ & \lf{0.369} & \lf{0.428} & \lf{0.424} & \lf{0.390} & \lf{$\mathbf{0.790}$} & \lf{0.718} \\
$v\sin i$ & \lf{0.515} & \lf{0.573} & \lf{0.582} & \lf{0.548} & \lf{$\mathbf{0.781}$} & \lf{0.714} \\
{[Fe/H]} & \lf{0.897} & \lf{0.906} & \lf{0.912} & \lf{0.931} & \lf{$\mathbf{0.938}$} & \lf{0.772} \\
age & \lf{0.625} & \lf{0.711} & \lf{0.704} & \lf{0.704} & \lf{$\mathbf{0.793}$} & \lf{0.710} \\
$T_{\rm eff}$ & \lf{0.980} & \lf{0.975} & \lf{0.983} & \lf{0.987} & \lf{$\mathbf{0.990}$} & \lf{0.963} \\
$\log g$ & \lf{0.956} & \lf{0.961} & \lf{0.967} & \lf{0.978} & \lf{$\mathbf{0.982}$} & \lf{0.945} \\
\bottomrule
\end{tabular}
\end{table}

\begin{table}[!ht]
\centering
\caption{\lf{$R^2$ of FAME vs.\ \citet{Leung2024} (L\&B) under a frozen ridge
probe, on the stars and draws of \Cref{tab:aion}. L\&B is given
its native inputs: 29 BP and 29 RP coefficients, BP$-$RP, $J-H$, $J-K$, the
parallax pseudo-luminosity and E(B$-$V) from the Combined19 dust map at the star's
parallax distance, as in its training; its concatenated output tokens
are probed (the better of its two embeddings in every row). FAME-gaia reads the
sampled XP spectrum and the astrometry channel. Age and activity (bold) are the
like-for-like labels. FAME-SSL: FAME pretrained without labels, all surveys (one training seed); it leads L\&B on rotation period, $v\sin i$, activity and age. Bold: best per row.}}
\label{tab:leungbovy}
\small
\begin{tabular}{lcccc}
\toprule
target & L\&B & FAME-gaia & FAME, all & FAME-SSL \\
\midrule
\textbf{age} & \lf{0.625} & \lf{0.630} & \lf{$\mathbf{0.768}$} & \lf{0.692} \\
\textbf{activity} & \lf{0.341} & \lf{0.346} & \lf{$\mathbf{0.637}$} & \lf{0.575} \\
$\log P_{\rm rot}$ & \lf{0.331} & \lf{0.310} & \lf{$\mathbf{0.804}$} & \lf{0.733} \\
$v\sin i$ & \lf{0.596} & \lf{0.528} & \lf{$\mathbf{0.807}$} & \lf{0.753} \\
{[Fe/H]} & \lf{0.812} & \lf{0.672} & \lf{$\mathbf{0.893}$} & \lf{0.726} \\
$T_{\rm eff}$ & \lf{$\mathbf{0.970}$} & \lf{0.923} & \lf{0.960} & \lf{0.927} \\
$\log g$ & \lf{$\mathbf{0.966}$} & \lf{0.943} & \lf{0.963} & \lf{0.938} \\
\bottomrule
\end{tabular}
\end{table}

\begin{table}[!ht]
\centering
\caption{\lf{$R^2$ under an MLP probe (protocol of \Cref{tab:fair}) against all four models, each on its own stars and draws: those of \Cref{tab:aion} for \citet{Leung2024} (L\&B, the better of its two embeddings per row), of \Cref{tab:specclip} for SpecCLIP (split head), and of \Cref{tab:desa} for DESA. AION-1 is in \Cref{tab:aion}. FAME uses all its surveys; K+L restricts it to DESA's two. Mean over 3 probe seeds; DESA has no $v\sin i$ row. Bold: best per row within each star set.}}
\label{tab:mlp_all}
\small
\setlength{\tabcolsep}{4pt}
\begin{tabular}{l cc cc ccc}
\toprule
 & \multicolumn{2}{c}{L\&B stars} & \multicolumn{2}{c}{SpecCLIP stars} & \multicolumn{3}{c}{DESA stars} \\
\cmidrule(lr){2-3}\cmidrule(lr){4-5}\cmidrule(lr){6-8}
target & L\&B & FAME & SpecCLIP & FAME & DESA & FAME-K+L & FAME \\
\midrule
\textbf{activity}  & \lf{0.341} & \lf{$\mathbf{0.558}$} & \lf{$\mathbf{0.655}$} & \lf{0.556} & \lf{0.056} & \lf{$\mathbf{0.154}$} & \lf{0.121} \\
$\log P_{\rm rot}$ & \lf{0.335} & \lf{$\mathbf{0.812}$} & \lf{0.433} & \lf{$\mathbf{0.804}$} & \lf{0.687} & \lf{$\mathbf{0.729}$} & \lf{0.671} \\
$v\sin i$          & \lf{0.594} & \lf{$\mathbf{0.832}$} & \lf{0.587} & \lf{$\mathbf{0.777}$} & -- & -- & -- \\
{[Fe/H]}           & \lf{0.817} & \lf{$\mathbf{0.938}$} & \lf{0.922} & \lf{$\mathbf{0.939}$} & \lf{0.908} & \lf{0.928} & \lf{$\mathbf{0.938}$} \\
\textbf{age}       & \lf{0.629} & \lf{$\mathbf{0.814}$} & \lf{0.719} & \lf{$\mathbf{0.834}$} & \lf{0.318} & \lf{$\mathbf{0.593}$} & \lf{0.591} \\
$T_{\rm eff}$      & \lf{0.969} & \lf{$\mathbf{0.990}$} & \lf{0.983} & \lf{$\mathbf{0.991}$} & \lf{0.944} & \lf{0.980} & \lf{$\mathbf{0.989}$} \\
$\log g$           & \lf{0.964} & \lf{$\mathbf{0.984}$} & \lf{0.973} & \lf{$\mathbf{0.983}$} & \lf{0.971} & \lf{0.980} & \lf{$\mathbf{0.984}$} \\
\bottomrule
\end{tabular}
\end{table}

\begin{figure}[!ht]
    \centering
    \includegraphics[width=\linewidth]{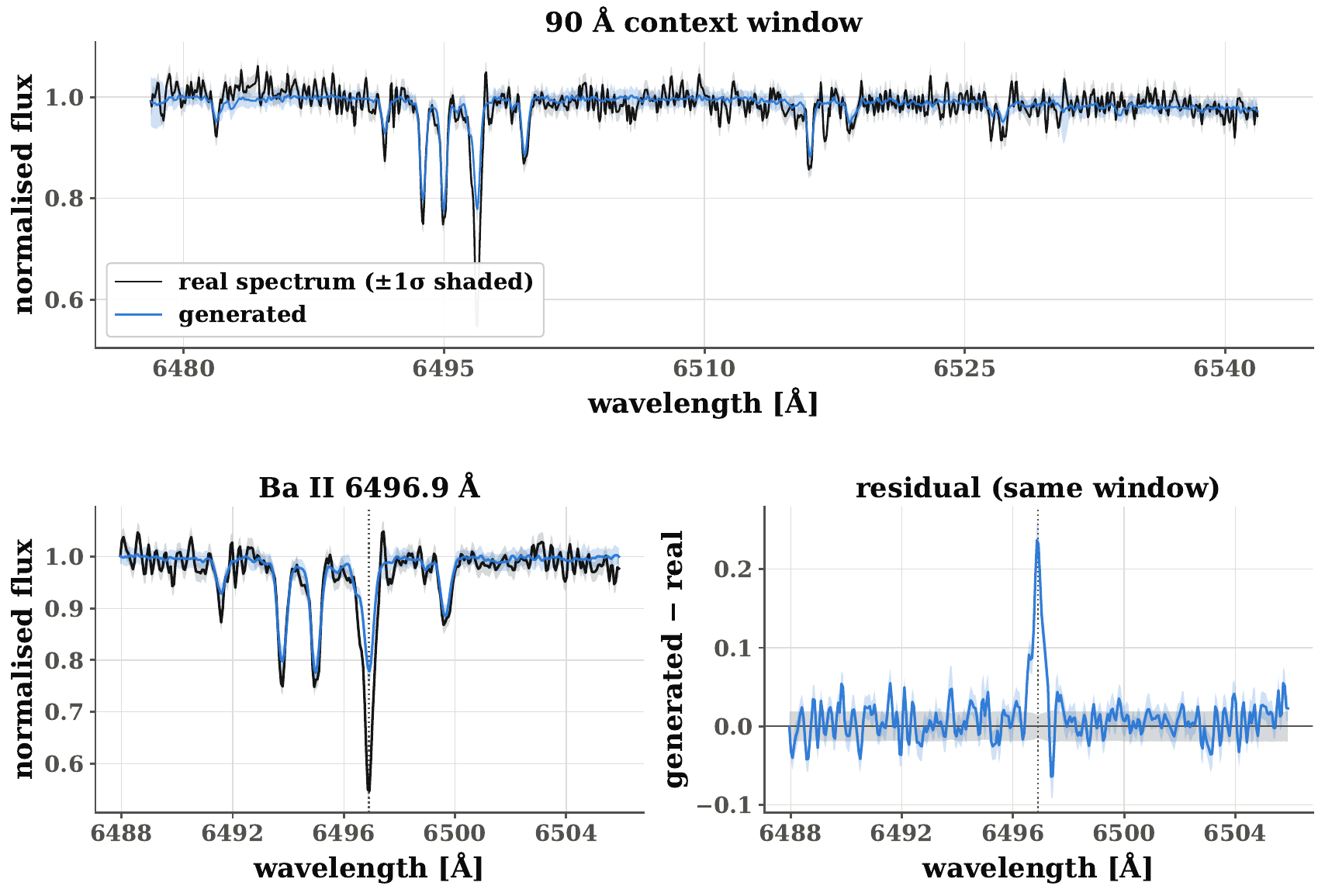}
    \caption{Cross-modal generation example of GALAH spectra. The blue curve is the sample mean with $32$ samples. The shaded region is the standard deviation. The black curve is the true spectra. The lower panel shows a small window around Ba \textsc{ii} line.}
    \label{fig:flow_example_galah}
\end{figure}

\begin{figure}[!ht]
    \centering
    \includegraphics[width=\linewidth]{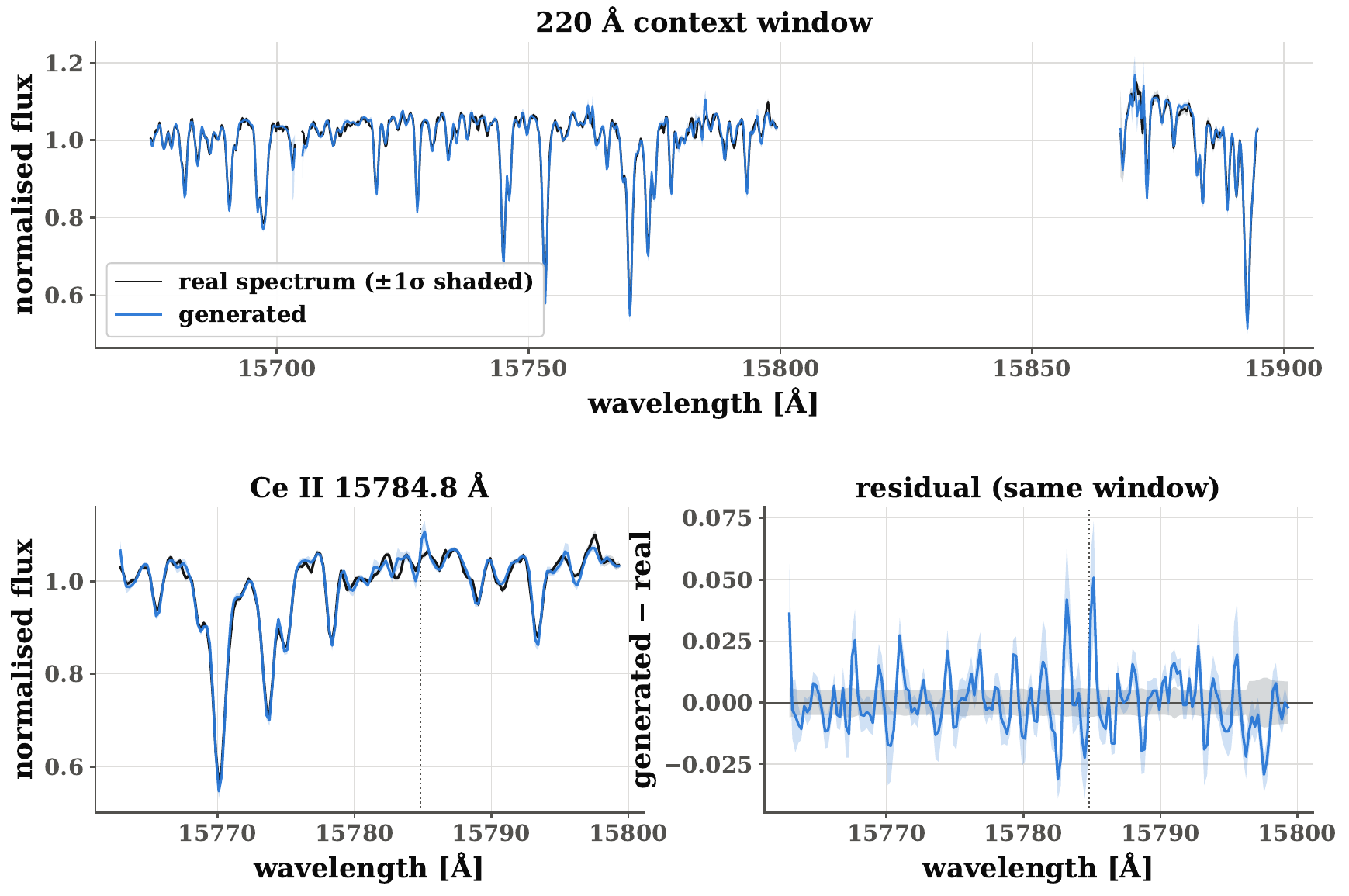}
    \caption{Cross-modal generation example of APOGEE spectra. The blue curve is the sample mean with $32$ samples. The shaded region is the standard deviation. The black curve is the true spectra. The lower panel shows a small window around Ce \textsc{ii} line.}
    \label{fig:flow_example_apogee}
\end{figure}

\paragraph{Cross-modal generation.}
\rev{\Cref{fig:flow_example_galah,fig:flow_example_apogee} show generated GALAH
and APOGEE spectra for \lf{test stars from the held-out sky regions} with that survey withheld
(\Cref{sec:generation}).}

%=============================================================================

\end{document}